\PassOptionsToPackage{table,dvipsnames}{xcolor}
\documentclass[10pt,letterpaper]{steer}
\usepackage{lmodern}

\pdfmapfile{=Inter.map}
\usepackage{amssymb,tabularx,array,pifont,multicol,xurl,float}
\usepackage{wrapfig,needspace}
\NewDocumentCommand{\SteerFigureInText}{O{} O{r} m}{%
  \par\Needspace{9\baselineskip}%
 \begin{wrapfigure}[#1]{#2}{0.49\linewidth}
    \centering
    \captionsetup{skip=3pt,justification=raggedright}%
    #3%
  \end{wrapfigure}}
\newcommand{\SteerBeside}[3]{%
  \par\addvspace{3pt}\noindent
  \begin{minipage}[t]{0.475\linewidth}\vspace{0pt}#3\end{minipage}\hfill
  \begin{minipage}[t]{0.50\linewidth}\vspace{0pt}%
    \centering\captionsetup{type=#1,skip=4pt,justification=raggedright,singlelinecheck=false}%
    #2%
  \end{minipage}\par\addvspace{4pt}}
\newcommand{\SteerFigureBeside}[2]{\SteerBeside{figure}{#1}{#2}}
\newcommand{\SteerTwinComparison}[2]{\SteerBeside{table}{\setlength{\tabcolsep}{2pt}#1}{#2}}
\newcommand{\SteerTwinTableWidth}{\linewidth}
\newcommand{\SteerEfficiencyWidth}{\linewidth}
\newcommand{\SteerEfficiencyFloat}[1]{}
\newcommand{\SteerAblationTables}[2]{%
  \begin{table}[t]
    \centering
    \captionsetup{position=top,skip=4pt,justification=raggedright,singlelinecheck=false}%
    \begin{minipage}[t]{0.455\linewidth}\vspace{0pt}#1\end{minipage}\hfill
    \begin{minipage}[t]{0.515\linewidth}\vspace{0pt}#2\end{minipage}
  \end{table}}
\newcommand{\SteerFigureFloat}[1]{}
\newcommand{\SteerFigureGap}[1]{}
\AddToHook{cmd/subsection/before}{%
  \par\ifnum\value{WF@wrappedlines}>1\relax
    \vspace{\dimexpr\baselineskip*\value{WF@wrappedlines}-\baselineskip\relax}%
    \WFclear
  \fi}
\setcitestyle{authoryear,round,semicolon}
\AtBeginDocument{\let\cite\citep\urlstyle{sf}}
\definecolor{linecolor2}{RGB}{232,238,220}
\providecommand{\cmark}{\ding{51}}
\providecommand{\xmark}{\ding{55}}

\title{Steer-S1: Scaling World-Action Models via\\Steerability Pretraining}
\newcommand{\FirstAuthor}{First Author}
\newcommand{\SecondAuthor}{Second Author}
\newcommand{\ProjectURL}{https://hanyangyu1021.github.io/Steer-S1/}         
\newcommand{\ManuscriptDate}{December 6, 2026}

\author[1, 2]{Hanyang~Yu}
\author[2,3\dagger]{Haitao~Lin}
\author[1]{Qijin~She}
\author[1]{Wun Lam Yeung}
\author[4, 2]{Yu~Liu}
\author[1]{Yutong~Wang}
\author[2,3]{Jingbo~Zhang}
\author[2,3]{Zeyu~Huang}
\author[2,3]{He~Zhang}
\author[1]{Zeming~Li}
\author[1,\dagger]{Ping~Tan}

\affiliation[1]{The Hong Kong University of Science and Technology\\
\textsuperscript{2}Tencent Robotics X,
\textsuperscript{3}Futian Laboratory,
\textsuperscript{4}Jilin University}
\contribution[\dagger]{Corresponding Author}

\metadata[Project Page]{\ifdefempty{\ProjectURL}{\textit{To be added}}%
  {\href{\ProjectURL}{\expandafter\nolinkurl\expandafter{\ProjectURL}}}}
\metadata[Code Page]{\url{https://github.com/hanyangyu1021/Steer-S1.git}%
\hfill\mbox{\textbf{Date:} \ManuscriptDate}}
\hypersetup{pdftitle={Steer-S1: Scaling World-Action Models via Steerability Pretraining},
  pdfauthor={\FirstAuthor, \SecondAuthor}}

\fancypagestyle{steertitle}{%
  \fancyhead[L]{\raisebox{-5.86mm}[10.5mm][0pt]{\includegraphics[height=10.5mm]{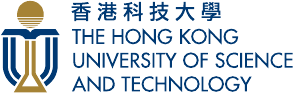}%
      \hspace{3mm}\raisebox{0mm}[0pt][0pt]{\includegraphics[height=10.5mm,trim=119bp 66bp 1496bp 102bp,clip]{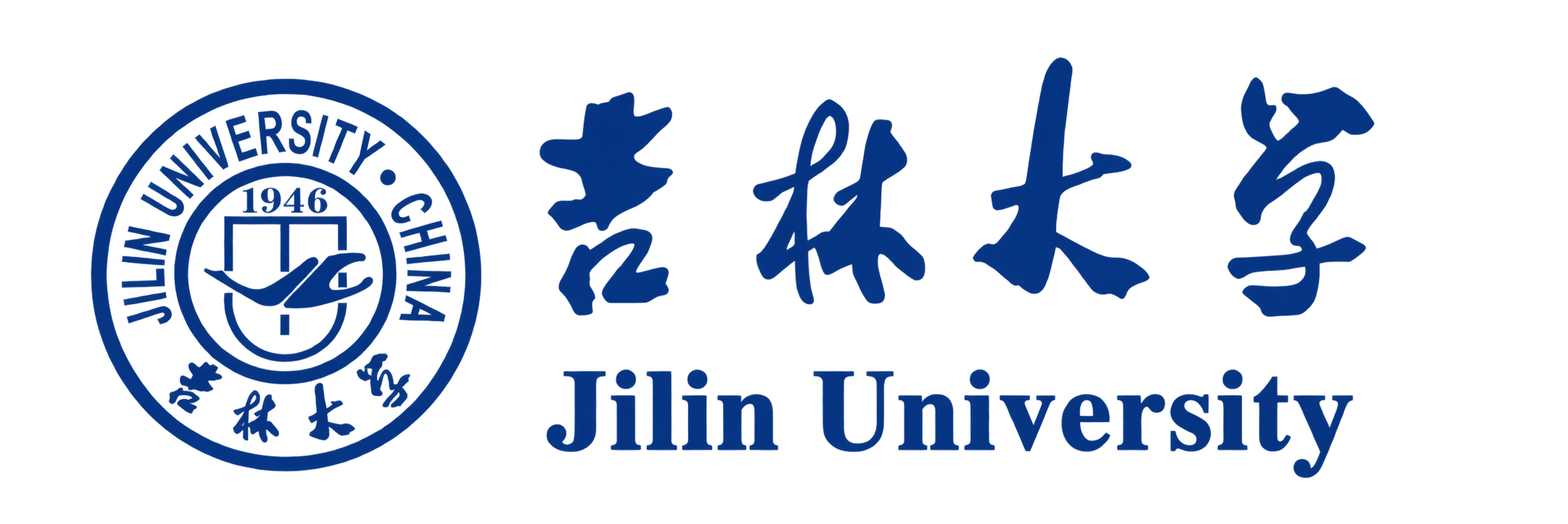}}}}%
  \fancyhead[R]{\raisebox{-3.01mm}[10.5mm][0pt]{\includegraphics[width=33mm]{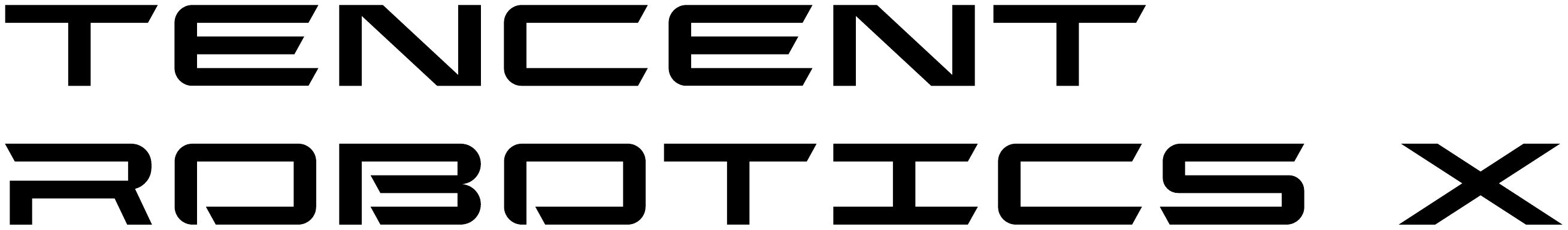}}}%
}

\abstract{\begingroup\renewenvironment{abstract}{}{}

\begin{abstract}
Robotic manipulation requires both task-level reasoning and precise, efficient action execution. Vision-language models (VLMs) provide strong task understanding and long-horizon reasoning, but using them for direct robot control is costly and imprecise. World-action models (WAMs) and vision-language-action models (VLAs) execute manipulation efficiently through learned action priors, yet struggle to generalize to novel tasks. We introduce \textbf{Steer-S1}, a steerable WAM that combines these strengths by using an external VLM to specify what to do, which object to interact with, and how to move. Steer-S1 translates this guidance into precise actions while retaining the efficiency of learned action priors. We enable this capability through \textit{Steerability Pretraining} on our 6,500-hour \textit{SteerData} corpus, which aligns heterogeneous robot demonstrations with subtask instructions, target boxes, and 2D end-effector trajectories. We further propose \textit{Guidance Progress Modeling (GPM)}, which jointly predicts actions and future visual states to capture scene dynamics and progress toward the guided objective. As pretraining data scales, downstream success rises by 55 percentage points with our approach versus 11 points with standard WAM pretraining. In simulation, Steer-S1 achieves 80.1\% overall success on RoboTwin~2.0 (+13.8 points in randomized scenes via VLM guidance) and leads on RoboDojo while using over 96\% fewer VLM tokens and up to 22$\times$ less wall-clock time per episode than direct VLM control. In real-world experiments, it performs fine manipulation independently and achieves over 85\% success on complex reasoning and in-context learning tasks with VLM guidance.
\end{abstract}\endgroup}

\begin{document}
\suppressfloats[t]
\maketitle
\thispagestyle{steertitle}
\vspace{-4mm}
\begin{figure}[!ht]
  \centering
  \includegraphics[width=\linewidth]{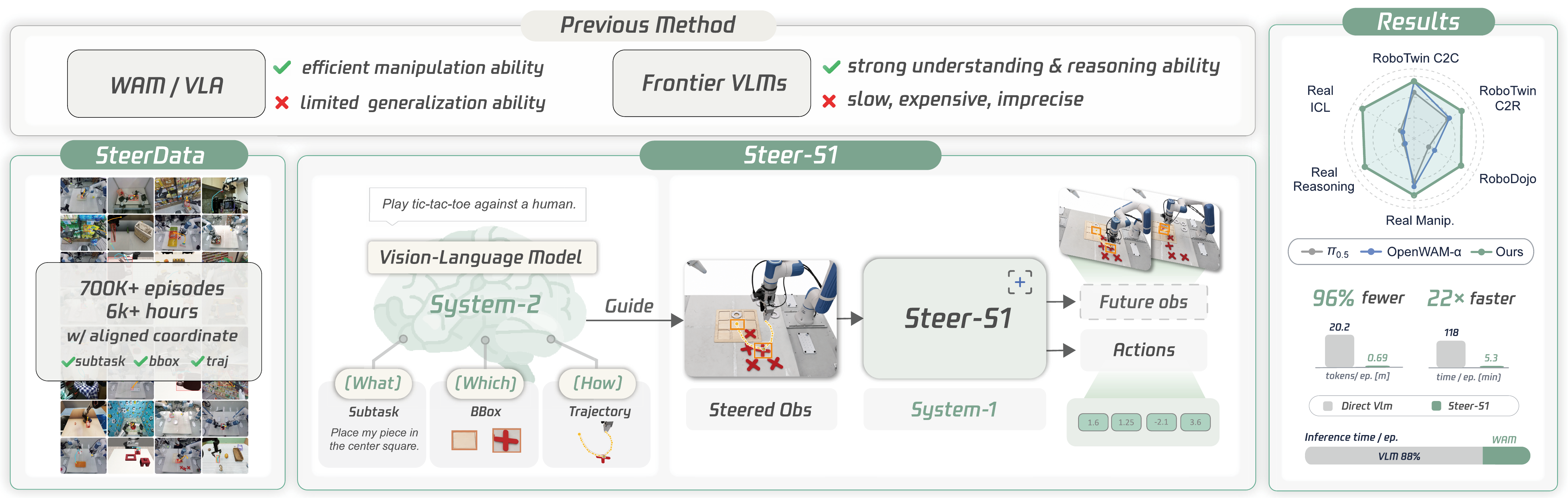}
  \caption{\textbf{Steer-S1 translates high-level VLM guidance into fine-grained robot actions.}
  \textbf{Top:} Frontier VLMs interpret complex tasks, while embodied policies provide fast, precise control.
  \textbf{Bottom left:} SteerData pairs 6,500 hours of robot demonstrations with subtask instructions, target boxes, and motion trajectories.
  \textbf{Center:} In tic-tac-toe, the VLM marks the target square, and Steer-S1 predicts actions and future observations.
  \textbf{Right:} The radar plot summarizes simulation and real-world performance, and the bar charts compare token usage and wall-clock time per episode against direct VLM control.}
  \label{fig:arxiv_teaser}\label{fig:overview}
\end{figure}

\section{Introduction}
\label{sec:introduction}
General-purpose vision-language models (VLMs) and embodied models offer complementary capabilities for robot control. Frontier VLMs can interpret complex instructions and plan across diverse tasks~\cite{openai2026gpt6astra, anthropic2026fable52}, but using them for direct control suffers from limited action precision, high latency, and API cost. Embodied models, including world-action models (WAMs) and vision-language-action models (VLAs), learn action priors from robot data that enable fine-grained control, yet their ability to generalize to unfamiliar settings remains limited~\cite{kim2024openvla,black2025pi05,wang2026openwam,liu2026segowam}. \emph{How can we pretrain a world-action model that manipulates efficiently on its own and can use VLM guidance when a task calls for broader understanding or reasoning?}

Our goal is to learn \emph{manipulation competence} and \emph{visual steerability} together, so that high-level guidance can direct the model’s actions while leaving fine-grained control to the model itself. In this work, we express guidance in three complementary forms: language subtasks specify \emph{what} to do, target boxes indicate \emph{which} object to interact with, and image-space trajectories indicate \emph{how} to move. Representing targets and motion in image space gives us a common interface for deployment and pretraining. At deployment, a VLM can specify boxes and trajectories directly in the camera view. For pretraining, the same spatial guidance can be obtained at scale from demonstrations by deriving target boxes from object tracks~\cite{carion2026sam3} and projecting recorded end-effector positions into the image plane~\cite{gu2023rttrajectory}.

We introduce \textbf{Steer-S1}, a world-action model learned through large-scale \textit{Steerability Pretraining} (Fig.~\ref{fig:overview}). To support training, we construct \textit{SteerData}, a 6,500-hour corpus of heterogeneous robot demonstrations that aligns subtask instructions and spatial guidance. 
To encourage guidance following, we introduce \textit{Guidance Progress Modeling (GPM)}, which trains Steer-S1 to jointly predict actions and future visual states. The predicted frames capture scene dynamics and guidance progress, with boxes tracking the designated objects and trajectories showing the motion that remains.
After Steerability Pretraining, Steer-S1 can operate within a two-system framework when tasks require scene reasoning or complex instruction following. A frontier VLM (System~2) selects the next subtask and specifies its target or intended motion. Steer-S1 (System~1) uses this guidance, its observations, and the robot state to generate fine-grained actions. The VLM can then assess progress from new observations and update its guidance.

As pretraining data increases from 750 to 6,500 hours, success on randomized RoboTwin tasks rises by 55 percentage points with Steerability Pretraining and by 11 points with standard WAM pretraining under the same downstream adaptation budget (Fig.~\ref{fig:pretraining_scale}). On the 50-task RoboTwin~2.0 benchmark, standalone Steer-S1 achieves 90.4\% success in clean scenes, and adding VLM guidance raises success from 55.6\% to 69.4\% in randomized scenes (Table~\ref{tab:robotwin_results}). On RoboDojo, VLM-guided Steer-S1 improves task success over direct VLM control while using over 96\% fewer VLM tokens per episode and reducing mean episode time by a factor of up to 22 (Table~\ref{tab:inference_efficiency}). On a real robot, Steer-S1 performs fine manipulation independently and completes reasoning and in-context learning tasks under VLM guidance (Section~\ref{sec:exp_realworld}).
To summarize, our contributions are:
\begin{enumerate}
    \item We introduce \textbf{Steer-S1}, a world-action model pretrained to manipulate independently and follow external guidance. As the pretraining corpus grows, \textbf{Steerability Pretraining} yields larger gains in downstream task success than standard WAM pretraining.

    \item We propose \textbf{Guidance Progress Modeling (GPM)}. Besides robot actions, the model predicts future frames in which boxes follow the designated objects and trajectories show the motion that remains.

    \item We construct \textbf{SteerData}, a corpus of 6,500 hours of robot demonstrations that aligns subtask instructions, target boxes, and motion paths with robot actions and future observations.

    \item We develop a \textbf{two-system framework} in which a frontier VLM specifies the next subtask, target, or motion and Steer-S1 generates the corresponding robot actions. On RoboDojo, this division of labor improves task success over direct VLM control while reducing VLM token usage by over 96\% and mean episode wall-clock time by up to 22$\times$.
\end{enumerate}

\section{Related Work}
\label{sec:related-work}

\paragraph{World-action models and vision-language-action models}
RT-2 and OpenVLA transfer pretrained vision-language representations to robot control by learning to predict actions from images and instructions~\cite{zitkovich2023rt2,kim2024openvla}. The $\pi_0$ family and GR00T N1 extend generalist control across tasks and embodiments~\cite{black2024pi0,black2025pi05,nvidia2025groot}, and $\pi_{0.7}$ shows how subtask prompts and visual subgoals can steer a generalist policy~\cite{pi2026steerable}. World-action models also use predictions of the physical future to inform control. VPP conditions actions on predictive features from a video diffusion model~\cite{hu2025vpp}, while PAD and UWM jointly denoise future observations and actions~\cite{guo2024pad,zhu2025uwm}. More recent work studies how video and action prediction interact and how these models scale with diverse training data~\cite{wang2026openwam,chen2026uniwam,guo2026vpp2}. Steer-S1 makes following external guidance an explicit objective of world-action pretraining, so the same model can manipulate independently or adapt its actions to a specified target and motion.

\paragraph{VLMs for robot control}
Frontier VLMs have been evaluated as direct robot controllers in simulation and on physical robots~\cite{zhang2026unexpected,guo2026transferring,chen2026show}. They can also guide a robot at a higher level. SayCan selects among available skills~\cite{ahn2022saycan}, VoxPoser constructs spatial value maps for a motion planner~\cite{huang2023voxposer}, and Hi Robot turns open-ended instructions and feedback into commands for a learned policy~\cite{shi2025hirobot}. DSWAM is particularly close to our deployment setting. Its WAM can act independently or use an optional VLM planner to decompose a task into language subtasks~\cite{zhu2026dswam}. Our focus is on pretraining the executor in such a system so that a VLM can steer both what the robot does and how it moves, while the executor determines the fine-grained actions from the current scene and robot state.

\paragraph{Spatial guidance for robot policies}
Spatial cues can enter a policy as external commands or arise as intermediate predictions. In the first setting, MOO and MaskWAM use visual cues to identify the object to manipulate~\cite{stone2023moo,yu2026maskwam}. RT-Trajectory conditions actions on trajectory sketches~\cite{gu2023rttrajectory}, RT-Affordance uses affordance plans~\cite{nasiriany2024rtaffordance}, and HAMSTER passes a coarse 2D path from a VLM to a downstream policy~\cite{li2025hamster}. InternVLA-M1 combines spatial grounding pretraining with spatially prompted action learning~\cite{internvlam1}. Closest to our steering interface, \citet{chen2026steerable} train policies to follow commands ranging from language subtasks to target points and gripper traces. Spatial prediction serves a different role in ECoT, which generates grounded reasoning steps before acting~\cite{zawalski2024ecot}, and in Pose-VLA, which learns spatial representations by predicting camera-centric poses~\cite{lin2026posevla}. MolmoAct connects the two settings by predicting a trajectory trace that a user can edit before action generation~\cite{lee2025molmoact}. Steer-S1 uses the supplied guidance to define part of its prediction target. Alongside actions, it predicts future frames in which boxes track the designated objects and paths retain only the motion that remains. This gives the model supervision on how its actions carry out the guidance.

\ProvideDocumentCommand{\SteerFigureInText}{O{} O{r} m}{}
\providecommand{\SteerFigureBeside}[2]{#2\par\begin{figure}[t]\centering #1\end{figure}}
\providecommand{\SteerFigureFloat}[1]{\begin{figure}[t]\centering #1\end{figure}}
\providecommand{\SteerFigureGap}[1]{\vspace{#1}}

\newcommand{\SteerDataFigure}{%
    \includegraphics[width=\linewidth]{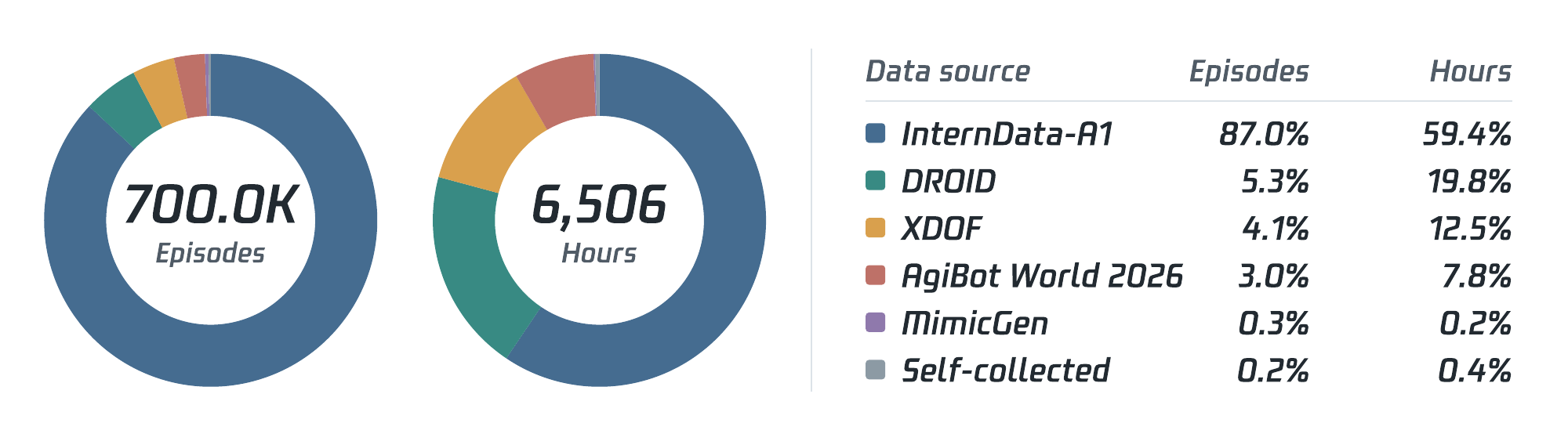}
    \SteerFigureGap{-7mm}
    \caption{Composition of the \textit{SteerData} corpus.}
    \label{fig:dataset}
}

\newcommand{\GuidanceTargetsFigure}{%
    \includegraphics[width=\linewidth]{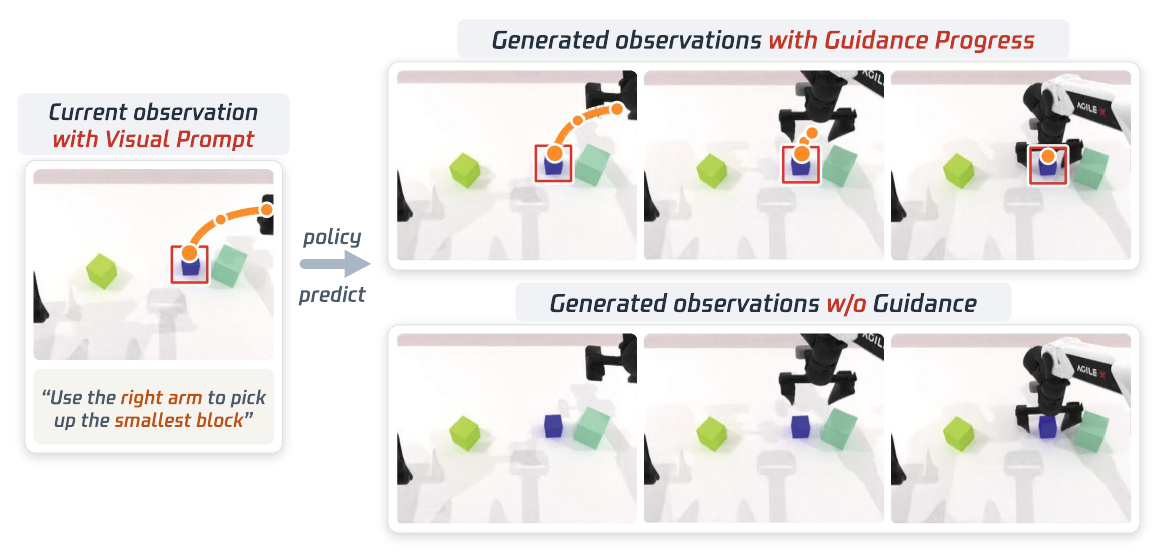}
    \SteerFigureGap{-8mm}
    \caption{\textbf{Guidance Progress Modeling (GPM).}
    Given coarse guidance, Steer-S1 jointly predicts actions and future frames.
    In target frames, unperturbed boxes track objects and dense paths
    show the remaining demonstrated motion.}
    \label{fig:gpm}
}

\newcommand{\GuidanceAugmentationFigure}{%
    \includegraphics[width=\linewidth]{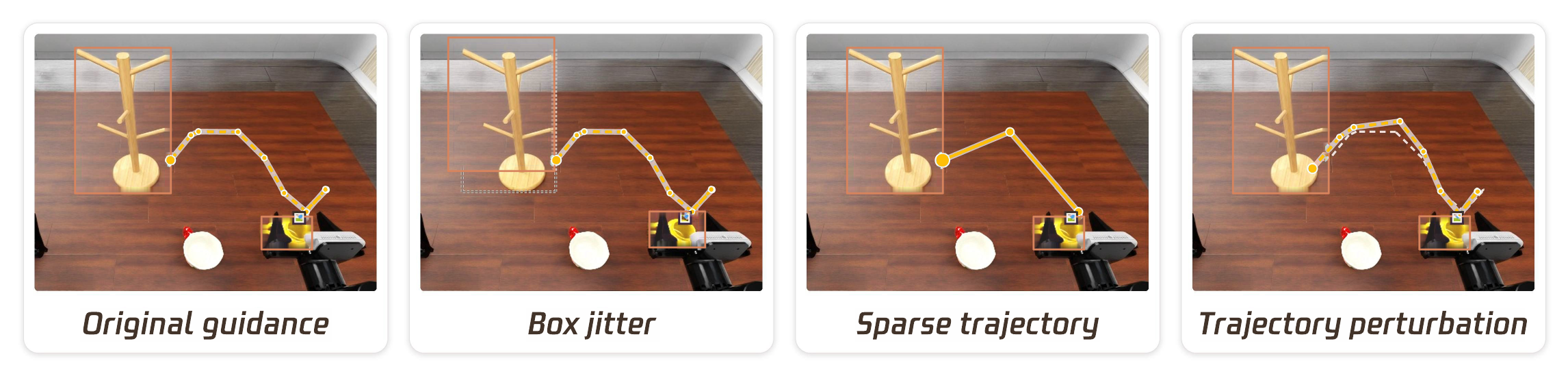}
    \SteerFigureGap{-6mm}
    \caption{\textbf{Guidance augmentation applied during post-training.}
    We perturb input boxes and trajectories through box jitter,
    keypoint sparsification, and spatial perturbations to reduce the train-test gap.}
    \label{fig:guidance_augmentation}
}

\newcommand{\PretrainingScaleFigure}{%
    \includegraphics[width=\linewidth]{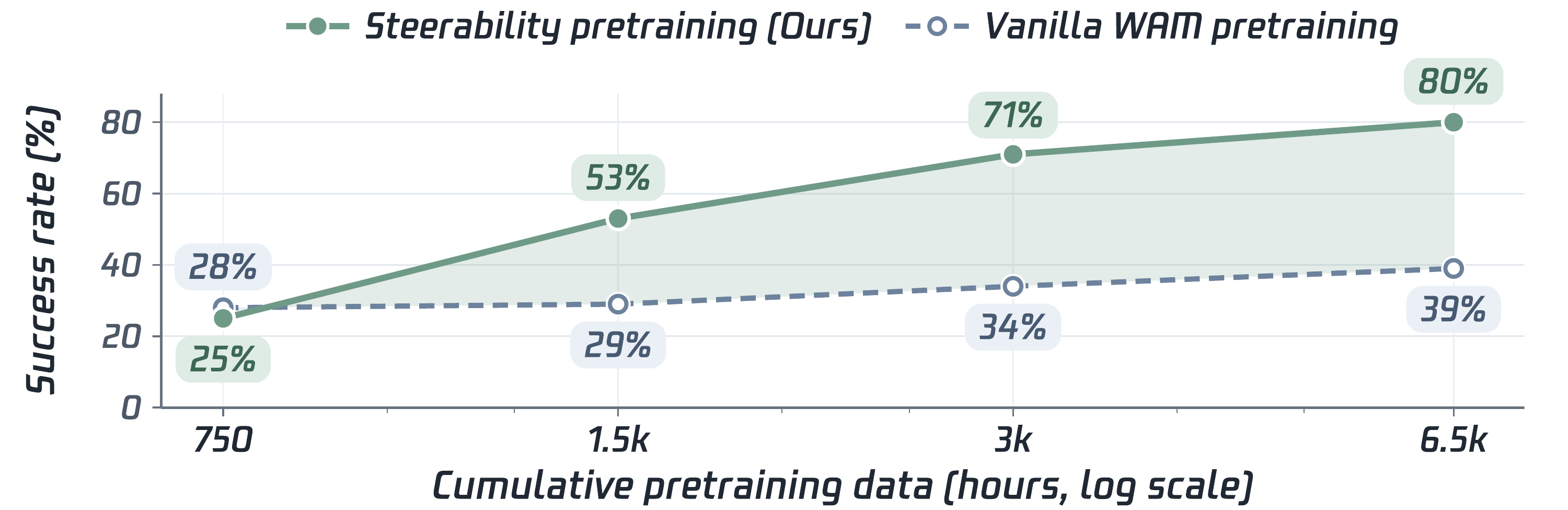}
    \SteerFigureGap{-7mm}
    \caption{Success on eight randomized RoboTwin~2.0 tasks as pretraining data increases, with a fixed downstream adaptation budget. Vanilla WAM acts from task instructions alone. \SteerModel{} receives System~2 guidance.}
    \label{fig:pretraining_scale}
}

\newcommand{\GuidanceAblationFigure}{%
    \includegraphics[width=0.8\linewidth]{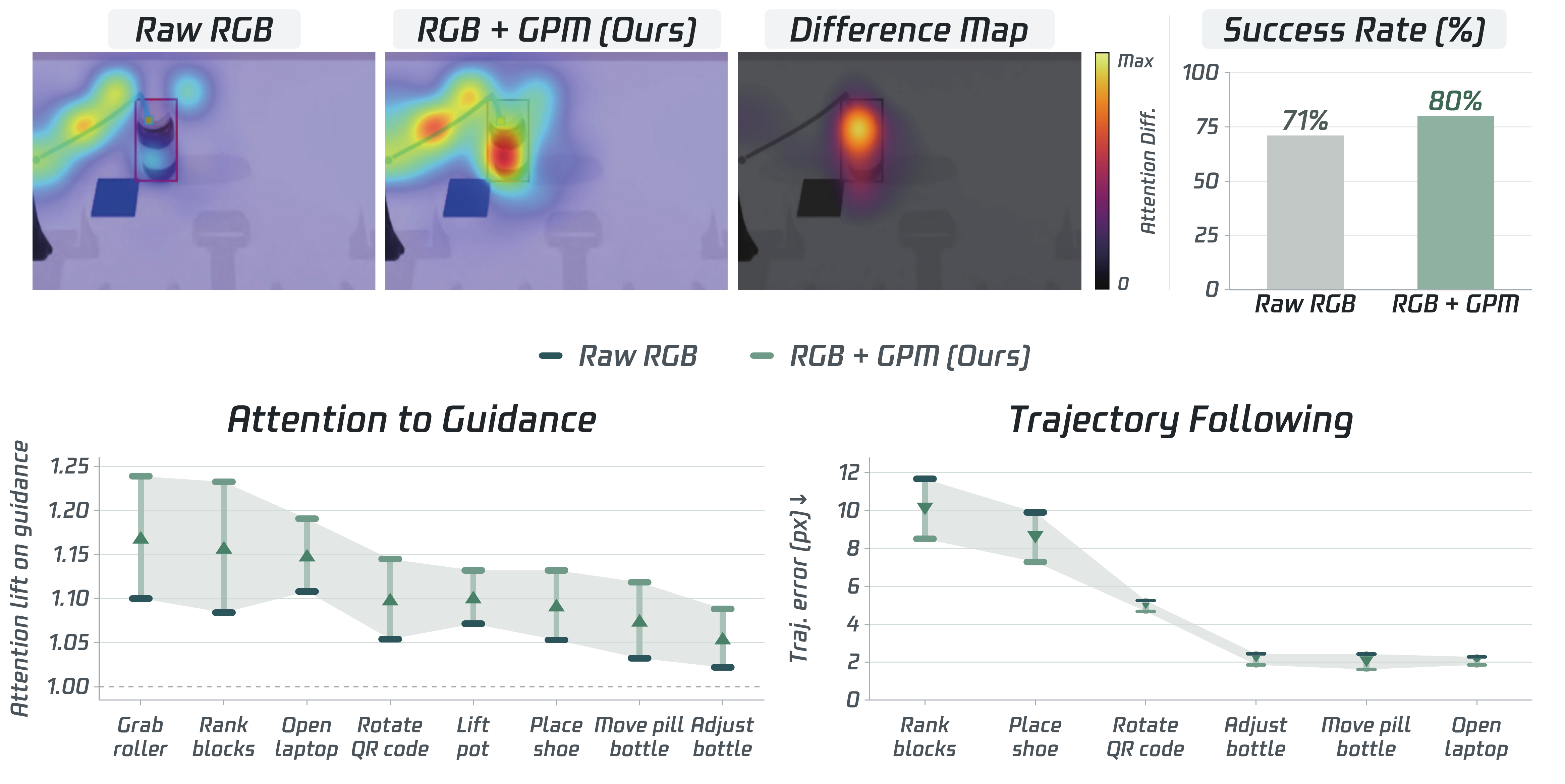}
    \caption{\textbf{Effect of GPM on guidance following.} The top row shows action-query attention maps, their difference, and task success. The bottom row compares attention lift on guided regions (left) and image-space tool-center-point trajectory error (right) under raw RGB and GPM supervision.}
    \label{fig:gpm_attention}
}

\section{Method}
\label{sec:steerwam}

\begin{figure*}[t]
    \centering
    \includegraphics[width=\textwidth]{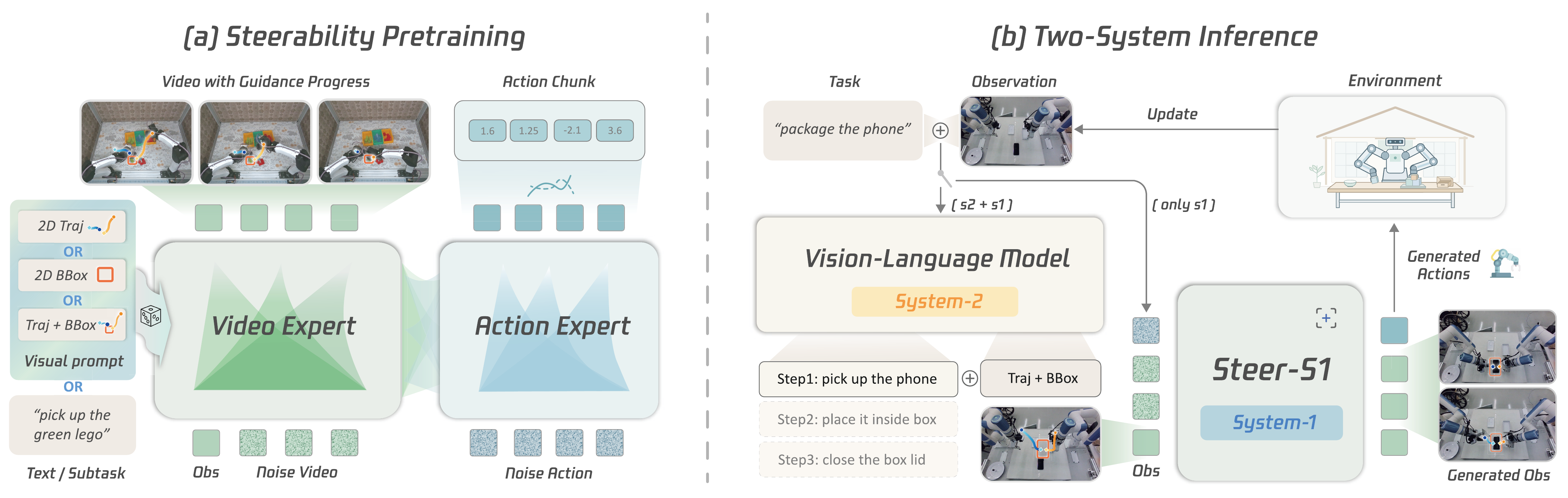}
    \vspace{-5mm}
    \caption{\textbf{Steer-S1 overview.}
    (a) Steer-S1 predicts actions and future frames that show guidance progress.
    (b) At inference, it acts independently or follows VLM guidance updated from new observations.}
    \label{fig:steers1_pipeline}
\end{figure*}

Steer-S1 develops manipulation competence and visual steerability through large-scale \textit{Steerability Pretraining}. Figure~\ref{fig:steers1_pipeline} shows how Steer-S1 learns to follow guidance during pretraining and uses that guidance at deployment. To support this joint learning objective, we construct SteerData (Section~\ref{sec:steerdata}), which aligns robot demonstrations with subtask instructions and spatial guidance. Steer-S1 learns from these demonstrations through joint action and future-state prediction, with Guidance Progress Modeling (GPM) providing visual supervision for progress along the supplied guidance (Section~\ref{sec:guided-world-action}). We pretrain the model at scale with guidance masking (Section~\ref{sec:pretraining}) and augment spatial guidance during post-training to improve robustness (Section~\ref{sec:posttraining}). At deployment, Steer-S1 can act independently or follow guidance from a foundation VLM in a two-system framework (Section~\ref{sec:two-system}).

\ifdefined\Needspace\Needspace{12\baselineskip}\fi
\subsection{SteerData: Steerable Robot Dataset}
\label{sec:steerdata}

\SteerFigureInText[9][l]{\SteerDataFigure}
We construct SteerData from six sources: InternData-A1,
DROID, XDOF, AgiBot World 2026, MimicGen~\cite{tian2026interndata, khazatsky2024droid,
allshire2026scalable,
agibotworld2026, mandlekar2023mimicgen}, and our
self-collected robot demonstrations.
Together, these sources comprise 700K episodes and
approximately 6,500 hours of data, covering diverse tasks,
environments, and robot embodiments
(Fig.~\ref{fig:dataset}).

\SteerFigureFloat{\SteerDataFigure}


\paragraph{Subtask and spatial annotations}
SteerData augments demonstrations with three complementary
forms of instruction.
We use Gemini 3.8 Flash~\cite{deepmind2026gemini38flash} to annotate demonstrations with subtask descriptions that specify the operation to perform.
Target boxes identify the relevant objects or regions, and 2D end-effector trajectories describe motion in image space.
Boxes and trajectory points use normalized image coordinates,
with camera and arm identities preserved.
We consolidate available annotations and supplement missing
ones, temporally aligning subtask descriptions, object tracks,
and end-effector trajectories with observations and robot actions.
For InternData-A1 and AgiBot World, we derive target boxes from object masks obtained with SAM~3~\cite{carion2026sam3}.

\begin{figure*}[t]
    \centering
    \includegraphics[width=0.95\textwidth]{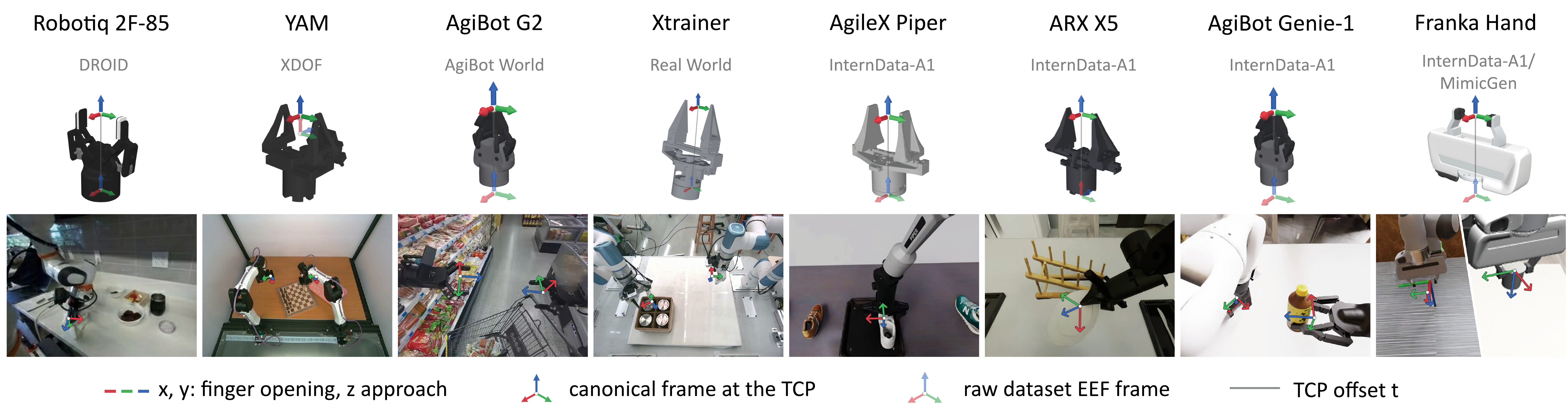}
    \caption{\textbf{TCP-centric end-effector frames.}
    Top: dataset-specific frames (translucent) and canonical
    TCP frames (solid), with their positional offsets shown
    in gray. Bottom: canonical frames projected into dataset
    images. Red, green, and blue indicate the $x$, $y$, and
    $z$ axes, respectively.}
    \label{fig:eef_frames}
\end{figure*}

\paragraph{TCP-centric action representation}
The source datasets use different end-effector reference points,
including the flange, wrist link, and gripper mount.
These differences affect both action representations and
projected trajectory annotations.
We therefore express end-effector poses in a common
tool-center-point (TCP) convention
(Figure~\ref{fig:eef_frames}).
The TCP lies between the fingertips, with the tool $z$-axis
along the fingers and the $y$-axis along the gripper opening
direction. Base axes follow a forward--left--up convention.
For each arm, the recorded pose is transformed as
\begin{equation}
    {}^{W}\mathbf{T}_{\mathrm{tcp}}
    =
    \mathbf{S}\,
    {}^{B}\mathbf{T}_{\mathrm{ee}}\,
    {}^{\mathrm{ee}}\mathbf{T}_{\mathrm{tcp}},
    \label{eq:tcp_frame}
\end{equation}
where ${}^{B}\mathbf{T}_{\mathrm{ee}}$ is the recorded
end-effector pose, $\mathbf{S}$ converts the base coordinate
convention, and ${}^{\mathrm{ee}}\mathbf{T}_{\mathrm{tcp}}$
is a fixed embodiment-specific transform that accounts for
the tool-axis convention and TCP offset.
When the grasp point is not provided, we estimate the offset
from annotated image-space traces.
This alignment ensures that actions and trajectory annotations
refer to the same physical point across embodiments.

\subsection{World-Action Modeling under Guidance}
\label{sec:guided-world-action}

Let $o_t$ and $s_t$ denote the visual observation and robot
state at time $t$. Steer-S1 receives a subtask instruction
$l_t$ and spatial guidance comprising target boxes
$\mathcal B_t$ and coarse image-space end-effector
trajectories $\mathcal T_t$.
It jointly generates an action chunk $A_t$ and a future
video $V_t$:
\begin{equation}
    (A_t,V_t)
    \sim p_\theta\!\left(
    \cdot \mid
    \mathcal R(o_t,\mathcal B_t,\mathcal T_t),s_t,l_t
    \right),
    \label{eq:guided_prediction}
\end{equation}
where $\mathcal R$ renders spatial guidance onto the
corresponding observation views.
$A_t$ contains the next $H_a$ robot actions, and $V_t$
contains $H_v$ future video frames.
Spatial guidance specifies the intended target and coarse
motion, while the model resolves depth, grasp configuration,
timing, and contact behavior from the current observations,
robot state, and learned action priors.
When spatial guidance is absent, $\mathcal R$ leaves the
observation unchanged.

\subsubsection{Architecture}
Steer-S1 adopts the Mixture-of-Transformers (MoT)
architecture of OpenWAM~\cite{wang2026openwam},
coupling a Wan2.2-TI2V-5B video
backbone~\cite{wan2025ti2v5b} with a dedicated action expert.
The two branches retain separate parameters and exchange
information through mixed attention.
The video branch models future visual states in latent space,
while the action branch models continuous robot actions.

\subsubsection{Guidance Progress Modeling}
\label{sec:gpm}
\SteerFigureInText[15][r]{%
    \vspace{-23pt}
    \captionsetup{skip=-4pt}%
    \GuidanceTargetsFigure}
A raw future frame shows how the scene changes, but leaves progress
along the supplied path implicit. GPM makes this progress visible
in the training target $V_t$. In each future frame, boxes track
the designated objects and each path shows only the motion still
to be completed (Figure~\ref{fig:gpm}).
For an input path $\tau_t$, its remaining portion at a future
timestamp $t_j$ is
\begin{equation}
    \tau_{t_j}^{\mathrm{rem}}
    = \operatorname{Suffix}(\tau_t,\rho_j),
    \label{eq:path_progress}
\end{equation}
where $\rho_j\in[0,1]$ denotes progress along the path.
The suffix operation removes completed segments and clips
the active segment at the progress position.
Progress is derived from the temporally aligned demonstration,
rather than elapsed time, so stationary intervals do not
consume the path.

Applying this operation to each arm gives the remaining
trajectories $\mathcal T_{t_j}^{\mathrm{rem}}$.
The future video target is then
\begin{equation}
    V_t =
    \left(
    \mathcal R\!\left(
    o_{t_j},\mathcal B_{t_j},
    \mathcal T_{t_j}^{\mathrm{rem}}
    \right)
    \right)_{j=1}^{H_v},
    \label{eq:gpm_target}
\end{equation}
where $t_1,\ldots,t_{H_v}$ are the sampled future timestamps
and $\mathcal B_{t_j}$ contains the tracked target boxes.
Once a trajectory is fully consumed, its target box remains
visible, preserving the identity of the designated object.

The existing video branch predicts these annotated frames alongside
the action branch's predictions, providing supervision for guidance
following without a separate progress head.

\SteerFigureFloat{\GuidanceTargetsFigure}

\subsection{Steerability Pretraining}
\label{sec:pretraining}

\paragraph{Joint training objective}
We train the video and action branches with a joint
flow-matching objective~\cite{lipman2023flow}.
Let $x_1^v=E(V_t)$ be the encoded visual target from
Section~\ref{sec:gpm} and
$x_1^a=A_t$ the normalized demonstrated action chunk,
where $E$ is the video encoder.
For each modality $d\in\{v,a\}$, we interpolate between
Gaussian noise $\epsilon^d$ and the clean target:
\begin{equation}
    x_q^d=(1-q)\epsilon^d+q x_1^d,
    \qquad
    v_*^d=x_1^d-\epsilon^d,
    \label{eq:flow_interpolation}
\end{equation}
where $q\in[0,1]$ is the flow time.
The model receives both noisy streams, their flow times,
and the conditions in Equation~\ref{eq:guided_prediction}.
Denoting the predicted velocity for modality $d$ by
$v_\theta^d$, the objective is
\begin{equation}
    \mathcal L
    =
    \mathbb E\!\left[
    \lambda_v
    \left\|v_\theta^v-v_*^v\right\|_{\mathrm{valid}}^2
    +
    \lambda_a
    \left\|v_\theta^a-v_*^a\right\|_{\mathrm{valid}}^2
    \right],
    \label{eq:joint_objective}
\end{equation}
where $\lambda_v$ and $\lambda_a$ balance the two modalities.
Each squared error is averaged over valid elements,
excluding padding and unavailable dimensions.

\paragraph{Guidance masking}
We pretrain Steer-S1 on SteerData to jointly develop manipulation competence and visual steerability. To support execution with or without external guidance, we adopt a \emph{guidance masking} strategy: bounding-box and trajectory guidance are independently omitted with a probability of 0.3, while language instructions at the task or subtask level are retained. This trains the model to use spatial guidance when available and to infer actions from observations, robot state, and language instructions when guidance is absent.

\ifdefined\Needspace\Needspace{8\baselineskip}\fi
\subsection{Steerability Post-training}
\label{sec:posttraining}
\SteerFigureInText[9][r]{%
    \vspace{-14pt}%
    \captionsetup{skip=-4pt}%
    \GuidanceAugmentationFigure}
During adaptation, spatial guidance is augmented to reduce the mismatch between demonstration-derived annotations and VLM-generated prompts. We jitter target boxes and vary trajectory horizons, keypoint density, and spatial offsets to simulate coarse and imprecise guidance.

These prompt perturbations apply only to the conditioning frame, while future visual targets retain unperturbed boxes and dense ground-truth paths for the action chunk. This trains the world-action model to refine coarse guidance into fine-grained actions and future visual predictions with accurately grounded boxes and trajectories.

\SteerFigureFloat{\GuidanceAugmentationFigure}

\subsection{Two-system Inference Framework}
\label{sec:two-system}

Steer-S1 can act directly from visual observations, robot state, and a task or subtask instruction. For tasks that benefit from scene interpretation or multi-step planning, we pair Steer-S1 (System~1) with a foundation VLM (System~2). The VLM can specify a familiar operation in a new scene by indicating which object to interact with and how to approach it.

At each planning step, the VLM $P_\phi$ takes the current observation $o_t$, episode-level instruction $L$, and task context $m_t$ as input. It predicts a subtask instruction $l_t$, target boxes $\mathcal B_t$, and coarse image-space paths $\mathcal T_t$ according to
\begin{equation}
    (l_t,\mathcal B_t,\mathcal T_t)
    = P_\phi(o_t,L,m_t).
    \label{eq:system2_guidance}
\end{equation}
Steer-S1 combines this guidance with $o_t$ and the robot state $s_t$ to generate an action chunk $A_t$. The coarse paths express the intended motion, leaving Steer-S1 to determine the precise movements, timing, and gripper actions needed for contact.

The robot performs the first $h\leq H_a$ actions in the chunk before the VLM receives a new observation. The task context retains earlier instructions and observed outcomes, allowing the VLM to assess progress, revise its guidance, or select the next subtask.

\providecommand{\SteerModel}{Steer-S1}

\section{Experiments}
\label{sec:experiments}

Our experiments address five questions:

\noindent\textbf{(Q1)}
How does \SteerModel{} perform on simulation benchmarks, and how much does external guidance improve its performance in out-of-distribution scenes?
(\Cref{sec:exp_simulation})

\noindent\textbf{(Q2)}
How well does \SteerModel{} perform on real-world manipulation, reasoning, and in-context learning tasks?
(\Cref{sec:exp_realworld})

\noindent\textbf{(Q3)}
How does pretraining data scale affect downstream task performance?
(\Cref{sec:exp_scaling})

\noindent\textbf{(Q4)}
How do spatial guidance, post-training augmentation, and Guidance Progress Modeling (GPM) affect task success and guidance following?
(\Cref{sec:exp_ablations})

\noindent\textbf{(Q5)}
How does \SteerModel{} affect task progress, success, and efficiency under different high-level models?
(\Cref{sec:exp_efficiency})

\subsection{Simulation Results}
\label{sec:exp_simulation}


\providecommand{\SteerTwinTableWidth}{0.6\linewidth}
\providecommand{\SteerTwinComparison}[2]{%
  \begin{table}[t]#1\end{table}%
  #2}
\SteerTwinComparison{%
    \centering
    \small
    \caption{Task success rates (\%) on RoboTwin 2.0.
    P.T. indicates robot-data pretraining. Shading marks the two highest values in each column, with the best in bold.}
    \label{tab:robotwin_results}
    \resizebox{\SteerTwinTableWidth}{!}{%
        \begin{tabular}{l|c|cc|c}
            \toprule
            Method & P.T. & C2C & C2R & Overall \\
            \midrule
            StarVLA~\cite{starvla2026}
            & \xmark & 46.52 & 3.16 & 24.84 \\
            Xiaomi Robotics-0~\cite{cai2026xiaomi}
            & \cmark & 62.86 & 18.22 & 40.54 \\
            $\pi_{0.5}$~\cite{black2025pi05}
            & \cmark & 70.66 & 46.00 & 58.33 \\
            FastWAM~\cite{yuan2026fastwam}
            & \xmark & 77.76 & 1.92 & 39.84 \\
            ImageWAM~\cite{zhang2026imagewam}
            & \xmark & 84.40 & 18.30 & 51.35 \\
            OpenWAM-$\alpha$~\cite{wang2026openwam}
            & \cmark & 89.40 & 48.70 & 69.05 \\
            UniWAM~\cite{chen2026uniwam}
            & \cmark & 75.12 & \cellcolor{linecolor2}67.56 & 71.34 \\
            \midrule
            \SteerModel{} (S1)
            & \cmark
            & \cellcolor{linecolor2}90.40
            & 55.60
            & \cellcolor{linecolor2}73.00 \\
            \SteerModel{} (S2+S1)
            & \cmark
            & \cellcolor{linecolor2}\textbf{90.80}
            & \cellcolor{linecolor2}\textbf{69.40}
            & \cellcolor{linecolor2}\textbf{80.10} \\
            \bottomrule
        \end{tabular}%
    }
}{%
\paragraph{Evaluation setup}
We evaluate \SteerModel{} on RoboTwin~2.0~\cite{chen2026robotwin} and RoboDojo~\cite{chen2026robodojo}. Our comparisons include VLA and WAM policies and VLMs that directly control the robot. Section~\ref{sec:exp_ablations} separately examines the effect of different spatial guidance inputs.

\paragraph{RoboTwin 2.0}
With only the task instruction, \SteerModel{} (S1) achieves 73.00\% overall success, above UniWAM (71.34\%) and OpenWAM-$\alpha$ (69.05\%) in Table~\ref{tab:robotwin_results}. Both configurations perform similarly under clean-to-clean evaluation (C2C), with success rates of 90.40\% for S1 and 90.80\% with guidance (see Appendix~\ref{app:s2_configs} for System~2 settings).}

Under clean-to-random evaluation (C2R), guidance raises success from 55.60\% to 69.40\%, a gain of 13.8 percentage points (per-task results in Table~\ref{tab:robotwin_per_task}, paired comparisons in Appendix~\ref{app:paired_task_execution}, and visual-prompt steering examples in Figs.~\ref{fig:robotwin_appendix}--\ref{fig:robotwin_appendix2}).

\begin{table*}[hbp]
    \centering
    \small
    \caption{\textbf{Performance comparison on RoboDojo.}
    Results of existing methods are taken from the official
    leaderboard. We report category-level scores and success
    rates (SR). The Average columns weight the five categories equally. The \SteerModel{} row uses GPT-6.1 Terra as System~2 with \texttt{medium} reasoning effort. Shading marks the two highest values in each column, with the best in bold.}
    \label{table:robodojo_comparison}
    \setlength{\tabcolsep}{3pt}
    \resizebox{\linewidth}{!}{%
        \begin{tabular}{l|c|cccccccccc|cc}
            \toprule
            \multirow{2}{*}{Method}
            & \multirow{2}{*}{Type}
            & \multicolumn{2}{c}{General.}
            & \multicolumn{2}{c}{Precision}
            & \multicolumn{2}{c}{Long}
            & \multicolumn{2}{c}{Memory}
            & \multicolumn{2}{c|}{Open}
            & \multicolumn{2}{c}{Average} \\
            \cmidrule(lr){3-4}
            \cmidrule(lr){5-6}
            \cmidrule(lr){7-8}
            \cmidrule(lr){9-10}
            \cmidrule(lr){11-12}
            \cmidrule(lr){13-14}
            & & Score & SR
            & Score & SR
            & Score & SR
            & Score & SR
            & Score & SR
            & Score & SR \\
            \midrule
            $\pi_{0.5}$~\cite{black2025pi05} & VLA
            & 13.38 & 8.17
            & 12.40 & 5.50
            & 23.54 & 14.67
            & 5.89 & 4.67
            & 1.98 & 1.67
            & 11.44 & 6.93 \\

            Spatial Forcing~\cite{li2025spatialforcing} & VLA
            & 14.12 & 9.34
            & 17.32 & 10.58
            & 23.26 & 14.58
            & 5.43 & 4.11
            & 1.78 & 1.58
            & 12.38 & 8.04 \\

            Hy-0.5-VLA~\cite{zhang2026hyvla} & VLA
            & 11.78 & 8.39
            & 13.81 & 8.00
            & 25.74 & 14.92
            & 13.37 & 12.11
            & 0.65 & 0.58
            & 13.07 & 8.80 \\

            \midrule
            FastWAM~\cite{yuan2026fastwam} & WAM
            & 5.87 & 3.83
            & 5.56 & 1.25
            & 16.97 & 8.25
            & 2.75 & 1.67
            & 0.78 & 0.75
            & 6.39 & 3.15 \\

            OpenWAM-$\alpha$~\cite{wang2026openwam} & WAM
            & 20.71 & 14.83
            & 18.45 & 9.25
            & 34.93 & 25.33
            & 10.41 & 9.11
            & 1.41 & 1.08
            & 17.18 & 11.92 \\
            VPP2~\cite{guo2026vpp2} & WAM
            & \cellcolor{linecolor2}36.38 & 29.50
            & \cellcolor{linecolor2}\textbf{43.03} & \cellcolor{linecolor2}\textbf{35.17}
            & \cellcolor{linecolor2}\textbf{56.28} & \cellcolor{linecolor2}\textbf{37.00}
            & \cellcolor{linecolor2}\textbf{56.01} & \cellcolor{linecolor2}\textbf{55.56}
            & 4.61  & 4.08
            & \cellcolor{linecolor2}39.26 & \cellcolor{linecolor2}32.26 \\
            \midrule
            GPT-6 Astra~\cite{zhang2026unexpected} & VLM
            & 33.36 & \cellcolor{linecolor2}30.50
            & 12.65 & 4.00
            & 21.45 & 8.25
            & 43.04 & 38.67
            & \cellcolor{linecolor2}\textbf{34.36} & \cellcolor{linecolor2}\textbf{31.00}
            & 28.97 & 22.48 \\
            \midrule
            \SteerModel{} (S2+S1) & VLM+WAM
            & \cellcolor{linecolor2}\textbf{41.96} & \cellcolor{linecolor2}\textbf{35.75}
            & \cellcolor{linecolor2}35.72 & \cellcolor{linecolor2}25.33
            & \cellcolor{linecolor2}48.91 & \cellcolor{linecolor2}35.33
            & \cellcolor{linecolor2}54.28 & \cellcolor{linecolor2}51.56
            & \cellcolor{linecolor2}27.48 & \cellcolor{linecolor2}23.24
            & \cellcolor{linecolor2}\textbf{41.67} & \cellcolor{linecolor2}\textbf{34.24} \\
            \bottomrule
        \end{tabular}%
    }
\end{table*}

\paragraph{RoboDojo}
With GPT-6.1 Terra~\cite{openai2026gpt61terra} as System~2, \SteerModel{} achieves the highest average
task-progress score (41.67) and success rate (34.24\%) among the methods
in Table~\ref{table:robodojo_comparison}. It outperforms OpenWAM-$\alpha$
on both metrics in all five categories. Compared against the standalone VLA and
WAM baselines, \SteerModel{} (S2+S1) leads on Generalization and Open and ranks
second only to VPP2 (\citealp{guo2026vpp2}; 14B video backbone) on Precision, Long, and Memory metrics.
Direct GPT-6 Astra control achieves higher success on Open tasks (31.00\% vs.\ 23.24\%). On Precision tasks, direct control succeeds in only 4.00\% of trials, compared with 25.33\% for Terra-guided
\SteerModel{}. This precision gap supports the two-system design, in which the VLM specifies the intention while a pretrained action model handles fine-grained execution (per-task results in Table~\ref{tab:robodojo_per_task} and steering visualizations in Figs.~\ref{fig:dojo_appendix}--\ref{fig:dojo_appendix2}).

\subsection{Real-world Evaluation}
\label{sec:exp_realworld}

We evaluate two configurations on eight XTrainer2 tasks (Fig.~\ref{fig:realworld_tasks}, with experimental details and per-condition results in Appendix~\ref{sec:app_realworld} and rollout visualizations in Figs.~\ref{fig:rw_standalone_rollouts}--\ref{fig:rw_guided_rollouts}). \SteerModel{} (S1) performs four manipulation tasks independently in Clean and Hard conditions. Hard pools trials with distractors or altered lighting. \SteerModel{} (S2+S1) pairs the same action model with a VLM for two reasoning and two in-context learning tasks.

\begin{figure*}[t]
  \centering
  \includegraphics[width=\textwidth]{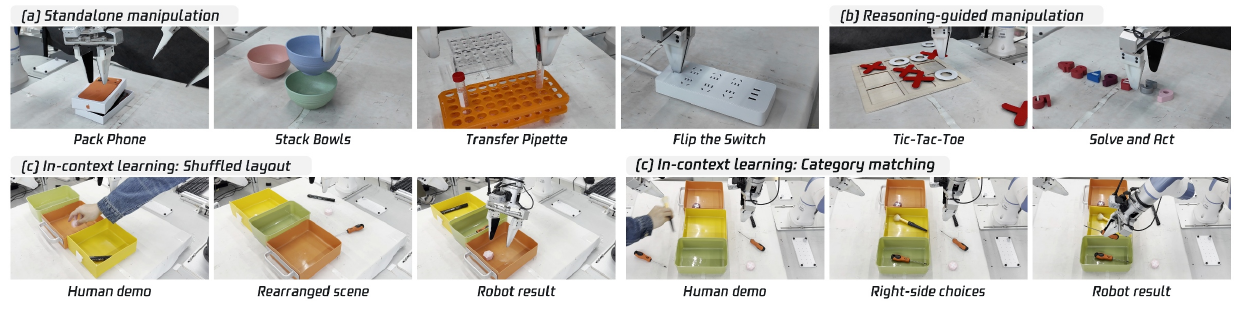}
  \vspace{-7mm}
    \caption{Real-world evaluation of \SteerModel{} on XTrainer2.
    (a) \SteerModel{} (S1) performs four manipulation tasks from task instructions alone.
    (b) In \SteerModel{} (S2+S1), the VLM selects a legal move or solves an equation, and the policy carries out the corresponding action.
    (c) The VLM infers object--box pairings or category matches from a human demonstration and guides the policy through the three placements.}
  \label{fig:realworld_tasks}
\end{figure*}

\begin{table*}[t]
    \centering\small
    \caption{Real-world manipulation performance (\%) on XTrainer2. \textsuperscript{*}Pack Phone reports the percentage of stages completed (pickup, placement, and lid closure). Other tasks report full-task success rates. Hard pools trials with distractors or altered lighting. Shading and bold mark the best result in each column.}
    \label{tab:realworld_tasks}
    \begin{tabular*}{\textwidth}{@{\extracolsep{\fill}}l*{8}{c}}
    \toprule
    & \multicolumn{2}{c}{Pack Phone\textsuperscript{*}}
    & \multicolumn{2}{c}{Stack Bowls}
    & \multicolumn{2}{c}{Transfer Pipette}
    & \multicolumn{2}{c}{Flip the Switch} \\
    \cmidrule(lr){2-3}\cmidrule(lr){4-5}
    \cmidrule(lr){6-7}\cmidrule(l){8-9}
    Method & Clean & Hard & Clean & Hard
    & Clean & Hard & Clean & Hard \\
    \midrule
    $\pi_{0.5}$~\cite{black2025pi05}
    & 58.3 & 45.8 & 85.0 & 62.5
    & 60.0 & 37.5 & 40.0 & 27.5 \\
    OpenWAM-$\alpha$~\cite{wang2026openwam}
    & 70.0 & 50.8
    & 90.0 & 60.0
    & 70.0 & 47.5
    & 50.0 & 37.5 \\
    \SteerModel{} (S1)
    & \cellcolor{linecolor2}\textbf{81.7}
    & \cellcolor{linecolor2}\textbf{67.5}
    & \cellcolor{linecolor2}\textbf{100.0}
    & \cellcolor{linecolor2}\textbf{77.5}
    & \cellcolor{linecolor2}\textbf{80.0}
    & \cellcolor{linecolor2}\textbf{55.0}
    & \cellcolor{linecolor2}\textbf{65.0}
    & \cellcolor{linecolor2}\textbf{50.0} \\
    \bottomrule
    \end{tabular*}
\end{table*}

\paragraph{Manipulation competence}
Using task instructions alone, \SteerModel{} outperforms both baselines
across all four tasks in clean and perturbed scenes
(Table~\ref{tab:realworld_tasks}). On \emph{Stack Bowls}, it succeeds
in all 20 clean trials and retains a success rate of 77.5\% (31 of 40
trials) under perturbation, compared with 62.5\% for $\pi_{0.5}$ and
60.0\% for OpenWAM-$\alpha$. \emph{Transfer Pipette} shows the largest
drop for \SteerModel{}, from 80.0\% in clean scenes to 55.0\% under
perturbation.

\begin{table}[t]
    \centering\small
    \caption{Full-task success rate (\%) over 20 trials per task and system on XTrainer2. The two in-context learning tasks require all three placements to be correct. Baselines are evaluated standalone, while \SteerModel{} (S2+S1) uses GPT-6.2 Sol as System~2. Shading and bold mark the best result in each column.}
    \label{tab:realworld_guided}
    \ifdim\linewidth<350pt
      \newcommand{\taskbreak}[1]{\\}
    \else
      \newcommand{\taskbreak}[1]{#1}
    \fi
    \setlength{\tabcolsep}{3pt}
    \begin{tabular*}{0.98\linewidth}{@{\extracolsep{\fill}}lcccc}
    \toprule
    & \multicolumn{2}{c}{Reasoning} & \multicolumn{2}{c}{In-Context Learning} \\
    \cmidrule(lr){2-3}\cmidrule(l){4-5}
    System & \shortstack{Tic-Tac-\taskbreak{}Toe} & \shortstack{Solve\taskbreak{ }and Act} & \shortstack{Shuffled\taskbreak{ }Layout} & \shortstack{Category\taskbreak{ }Matching} \\
    \midrule
    $\pi_{0.5}$~\cite{black2025pi05} & 0.0 & 15.0 & 25.0 & 5.0 \\
    OpenWAM-$\alpha$~\cite{wang2026openwam} & 0.0 & 10.0 & 20.0 & 0.0 \\
    \SteerModel{} (S2+S1) & \cellcolor{linecolor2}\textbf{85.0} & \cellcolor{linecolor2}\textbf{95.0} & \cellcolor{linecolor2}\textbf{100.0} & \cellcolor{linecolor2}\textbf{90.0} \\
    \bottomrule
    \end{tabular*}
\end{table}

\paragraph{Reasoning-guided manipulation}
In \emph{Tic-Tac-Toe}, the VLM selects a move from the current board state and \SteerModel{} places the piece. The system wins or draws without an
illegal move in 17 of 20 games. Neither standalone baseline meets this criterion in any trial (Table~\ref{tab:realworld_guided}). In \emph{Solve and Act}, the VLM identifies the missing number or symbol and \SteerModel{} manipulates the selected piece. The system succeeds in
19 of 20 trials, compared with three for $\pi_{0.5}$ and two for OpenWAM-$\alpha$.

\paragraph{In-context learning}
For both tasks, the only placement demonstrations used for adaptation come from a shared collection of 50 generic object-to-box episodes (Appendix~\ref{app:xtrainer_adaptation}). These demonstrations do not specify either task's placement rule. At test time, the VLM infers the placement rule from a human demonstration and guides \SteerModel{} to grasp and place each object. In \emph{Shuffled Layout}, the system must recover three demonstrated object--box pairings after both the objects and boxes
are rearranged. In \emph{Category Matching}, it must identify objects on the right that match the demonstrated objects by category and place them in the demonstrated box. The system completes all three placements in 20 of 20 trials on \emph{Shuffled Layout} and 18 of 20 on \emph{Category Matching} (Table~\ref{tab:realworld_guided}). The standalone baselines achieve only 20--25\% success on \emph{Shuffled Layout} and at most 5\% on \emph{Category Matching}.

\SteerFigureBeside{%
    \ifdefined\SteerBeside\vspace{\baselineskip}\fi
    \PretrainingScaleFigure}{%
\subsection{Effect of Pretraining Scale}
\label{sec:exp_scaling}

We vary the pretraining corpus from 750 to 6,500 hours, holding the data-source proportions and downstream adaptation budget fixed. We evaluate both approaches on the same eight randomized RoboTwin~2.0 tasks (Appendix~\ref{app:robotwin_ablation_tasks}). Vanilla WAM uses the demonstrations without spatial guidance during pretraining and acts from task instructions alone at evaluation. \SteerModel{} learns from the same demonstrations with spatial guidance and receives guidance from Gemini~4 Argon (System~2) at evaluation.}

At 750 hours, guided \SteerModel{} achieves 25\% success, compared with 28\% for standalone vanilla WAM (Fig.~\ref{fig:pretraining_scale}). At 6,500 hours, success reaches 80\% and 39\%, respectively. With the inference setup fixed within each curve, scaling the data thus yields a 55-percentage-point gain for guided \SteerModel{} and an 11-point gain for standalone WAM. This pattern suggests that additional demonstrations help \SteerModel{} use spatial guidance more effectively in unfamiliar scenes.

\subsection{Ablation Studies}
\label{sec:exp_ablations}

\paragraph{Spatial guidance}
We first vary the guidance available at inference (Table~\ref{tab:guidance_ablation}a). On eight RoboTwin 2.0 C2R tasks, success rises from 35\% with language alone to 54\% with target boxes and 72\% with trajectories. Providing both raises success to 80\%, an eight-point gain over trajectories alone.

\paragraph{Post-training augmentation}
To assess the combined effect of post-training augmentation, we compare
the full recipe shown in Fig.~\ref{fig:guidance_augmentation} with a
variant that disables trajectory augmentation, box jitter, cropping,
and rotation. We evaluate both policies on the same 15 episode seeds per
task. Removing the augmentations reduces success from 80\% to 61\%
(Table~\ref{tab:guidance_ablation}b), suggesting that they help the
policy generalize from demonstration-derived guidance during training
to VLM-generated guidance at inference.

\providecommand{\SteerEfficiencyWidth}{0.6\linewidth}
\providecommand{\SteerAblationTables}[2]{\begin{table}[t]#1\end{table}}
\providecommand{\SteerEfficiencyFloat}[1]{\begin{table}[t]#1\end{table}}
\newcommand{\SteerEfficiencyTable}{%
    \centering
    \small
    \caption{Direct and guided control on ten RoboDojo tasks. Mode is VLM reasoning effort. Tokens and wall time are episode means. Shading marks the better result per VLM.}
    \label{tab:inference_efficiency}
    \setlength{\tabcolsep}{2pt}
    \renewcommand{\arraystretch}{1.02}
    \resizebox{\SteerEfficiencyWidth}{!}{%
        \begin{tabular}{l|c|cc|cc}
            \toprule
            Configuration & Mode & Score $\uparrow$ & SR (\%) $\uparrow$
                          & \shortstack{Tokens\\(M) $\downarrow$} & \shortstack{Time\\(min) $\downarrow$} \\
            \midrule
            Astra (Direct) & xhigh
                & 37.81 & 26.0 & 22.65 & 179 \\
            Astra (\SteerModel{}) & xhigh
                & \cellcolor{linecolor2}\textbf{57.50}
                & \cellcolor{linecolor2}\textbf{42.0}
                & \cellcolor{linecolor2}\textbf{0.89} 
                & \cellcolor{linecolor2}\textbf{18.7} \\
            \midrule
            Terra (Direct) & medium
                & 6.50 & 0.0 & 20.22 & 118 \\
            Terra (\SteerModel{}) & medium
                & \cellcolor{linecolor2}\textbf{45.60}
                & \cellcolor{linecolor2}\textbf{34.0}
                & \cellcolor{linecolor2}\textbf{0.69} 
                & \cellcolor{linecolor2}\textbf{5.3} \\
            \bottomrule
        \end{tabular}%
    }
}
\SteerAblationTables{%
    \centering\small
    \caption{Spatial guidance on eight RoboTwin 2.0 C2R tasks. (a) varies inference inputs. (b) varies augmentation with VLM boxes and paths fixed.}
    \label{tab:guidance_ablation}
    \footnotesize
    \setlength{\tabcolsep}{2pt}
    \begin{tabular*}{\linewidth}{@{\extracolsep{\fill}}llc@{}}
        \toprule
        Ablation & Setting & SR (\%) $\uparrow$ \\
        \midrule
        \multirow{4}{*}{(a) Inference guidance}
            & Language only    & 35 \\
            & Bounding box     & 54 \\
            & Trajectory       & \cellcolor{linecolor2}72 \\
            & Box + trajectory & \cellcolor{linecolor2}\textbf{80} \\
        \midrule
        \multirow{2}{*}{(b) Post-training}
            & No augmentation   & 61 \\
            & Full augmentation & \cellcolor{linecolor2}\textbf{80} \\
        \bottomrule
    \end{tabular*}
}{\SteerEfficiencyTable}

\begin{figure}[tbp]
    \centering
    \GuidanceAblationFigure
\end{figure}

\paragraph{Guidance Progress Modeling}
To isolate the effect of GPM, we keep guidance inputs, action supervision, and training settings fixed and vary only the future visual targets. Predicting raw RGB frames yields 71\% success on the eight-task evaluation. Success rises to 80\% when the targets also track the designated objects and show the remaining motion paths. GPM reduces image-space tool-center-point trajectory error on all six tasks shown in Fig.~\ref{fig:gpm_attention} (bottom right). It also increases attention lift on guided regions across all eight tasks (bottom left, with additional attention maps in Fig.~\ref{fig:gpm_attention_appendix}).

We measure lift as the ratio of action-query attention mass on the same regions with and without guidance, averaged over layers 5--10, attention heads, and denoising steps.

\subsection{VLM Efficiency and Model Choice}
\label{sec:exp_efficiency}
Following the RoboDojo evaluation protocol of \citet{galbot2026astra},
we compare direct control with \SteerModel{} (S2+S1) for Astra and Terra on ten RoboDojo tasks with five cases per task (Table~\ref{tab:inference_efficiency}). In direct control, each VLM supplies end-effector targets and gripper commands to the same local motion planner and controller. In guided control, the VLM specifies the subtask and spatial guidance, and \SteerModel{} generates the actions. Within each VLM, we match reasoning effort, observations, and resource limits across configurations.

\SteerEfficiencyFloat{\SteerEfficiencyTable}

With \SteerModel{} as the shared executor, Astra's success rate rises
from 26\% to 42\%, and Terra's rises from 0\% to 34\%.
Each VLM uses over 96\% fewer tokens per episode than under direct
control. Mean wall-clock time per episode drops from 179 to 18.7
minutes for Astra and from 118 to 5.3 minutes for Terra.
Guided Terra (\texttt{medium}) also surpasses direct Astra (\texttt{xhigh}) in success rate (34\% vs.\ 26\%) and progress score (45.60 vs.\ 37.81), using about $1/33$ as many VLM tokens and $1/34$ of the wall-clock time per episode.
Thus, even though Terra completes no tasks under direct control, it can serve as an effective planner by specifying 2D targets and coarse paths for \SteerModel{} to turn into actions.
Appendix~\ref{sec:appendix-efficiency} details the control configurations, evaluation cases, and metric definitions.

\section{Conclusion and Limitations}
\label{sec:discussion-and-limitations}
\label{sec:conclusion}

Steerability Pretraining prepares \SteerModel{} for both independent
manipulation and VLM-guided control. On RoboDojo, guiding \SteerModel{} with a VLM improves task success over direct VLM control while using fewer VLM tokens per episode
and running faster in wall-clock time. With the downstream adaptation budget held fixed, scaling Steerability Pretraining yields substantially larger gains in task success than scaling standard WAM pretraining. These findings invite us to rethink the role of VLA and WAM policies.
Their action priors support autonomous manipulation and let frontier
VLMs act precisely and efficiently.

\SteerModel{} has limitations. First, even with accurate VLM guidance,
it can struggle with motions that are rare in its pretraining data.
Broader coverage of physical interactions could improve generalization
to such motions. Second, requesting guidance adds latency. On our robot,
a VLM call takes about 4\,s, while \SteerModel{} predicts an action
chunk in about 150\,ms. This motivates a router that decides when
the policy can continue on its own and when to request fresh VLM guidance.


\clearpage
\FloatBarrier
\bibliographystyle{plainnat}
{\small\setlength{\bibsep}{3pt}\bibliography{main}}

\setcounter{figure}{0}
\setcounter{table}{0}
\setcounter{equation}{0}
\renewcommand{\thefigure}{S\arabic{figure}}
\renewcommand{\thetable}{S\arabic{table}}
\renewcommand{\theequation}{S\arabic{equation}}
\renewcommand{\theHfigure}{supp.\arabic{figure}}
\renewcommand{\theHtable}{supp.\arabic{table}}
\renewcommand{\theHequation}{supp.\arabic{equation}}
\clearpage
\appendix

\clearpage
\section{VLM Configurations and Efficiency Evaluation}
\label{sec:appendix-efficiency}

\subsection{Control configurations}
\label{app:s2_configs}

On RoboTwin~2.0, \textbf{Gemini 4 Argon} provides System~2 guidance for the full 50-task benchmark (Table~\ref{tab:robotwin_results}), the pretraining scale study (Fig.~\ref{fig:pretraining_scale}), and the ablations (Table~\ref{tab:guidance_ablation} and Fig.~\ref{fig:gpm_attention}). The full RoboDojo leaderboard evaluation uses \textbf{GPT-6.1 Terra} with \texttt{medium} reasoning effort (Table~\ref{table:robodojo_comparison}). On XTrainer2, the four reasoning and in-context learning tasks use \textbf{GPT-6.2 Sol} with \texttt{low} reasoning effort (Table~\ref{tab:realworld_guided} and Appendix~\ref{app:xtrainer_s2_protocol}).

For the RoboDojo efficiency study (Table~\ref{tab:inference_efficiency}), we evaluate GPT-6 Astra with \texttt{xhigh} reasoning effort and GPT-6.1 Terra with \texttt{medium} reasoning effort. Within each VLM, we match reasoning effort, observation access, and resource limits across direct and guided control. Both direct configurations use the same motion planner and controller. Both guided configurations use the same frozen \SteerModel{} checkpoint and pass subtask instructions and spatial guidance through the same interface.

Comparing direct and guided control within each VLM measures how
delegating action execution affects task performance, token usage, and wall-clock time per episode.
Comparing Astra and Terra with the executor fixed measures how
sensitive guided execution is to the choice of high-level model
at the specified reasoning settings.

\subsection{Evaluation cases}

We follow the case selection of \citet{galbot2026astra}. All four configurations in Table~\ref{tab:inference_efficiency} use the same 50 cases, with five cases per task across ten tasks. Each case is identified by its task, layout condition, and layout ID (Table~\ref{tab:efficiency-cases}). We use evaluation seed~0 and set the reset seed to the layout ID.

\begin{table}[!htbp]
    \centering
    \small
    \caption{RoboDojo cases used for efficiency evaluation. The evaluation set contains ten tasks with five cases per task (50 cases in total).}
    \label{tab:efficiency-cases}
    \begin{tabular}{lll}
        \toprule
        Task ID & Standard layout IDs & Random layout IDs \\
        \midrule
        \texttt{organize\_table}
            & 0, 1, 2, 3, 4 & --- \\
        \texttt{classify\_objects\_by\_language}
            & 0, 1, 2, 3, 4 & --- \\
        \texttt{imitate\_sorting\_sequence}
            & 0, 1, 2, 3, 4 & --- \\
        \texttt{arrange\_largest\_number}
            & 0, 1 & 0, 1, 2 \\
        \texttt{pack\_objects\_into\_box}
            & 0, 1 & 0, 1, 2 \\
        \texttt{classify\_objects}
            & 0, 1, 2, 3, 4 & --- \\
        \texttt{build\_tower}
            & 0, 1, 2, 3, 4 & --- \\
        \texttt{make\_kong}
            & 0, 1, 2, 3, 4 & --- \\
        \texttt{fold\_clothes}
            & 0, 1 & 0, 1, 2 \\
        \texttt{put\_bottles\_into\_dustbin}
            & 0, 1, 2, 3, 4 & --- \\
        \bottomrule
    \end{tabular}
\end{table}

\subsection{Metrics}

\paragraph{Task performance.}
Score is the mean native RoboDojo task-progress score on a 0--100 scale. Success rate (SR) is the percentage of the 50 evaluated cases that achieve full task success. For Astra (Direct), we use the Score and SR reported by \citet{galbot2026astra}.

\paragraph{Token usage and wall-clock time.}
For each episode, we sum input and output tokens across all VLM requests, counting cached input tokens once. Wall-clock time measures elapsed time for the entire episode, including VLM calls and robot actions. Table~\ref{tab:inference_efficiency} reports mean tokens (millions) and mean elapsed time (minutes) across all 50 episodes, including failures.

\clearpage
\suppressfloats[t]
\section{Policy Performance and Task Execution}

\subsection{RoboTwin Ablation Tasks}
\label{app:robotwin_ablation_tasks}
The pretraining-scale study and the spatial guidance, post-training augmentation, and GPM ablations use the same eight RoboTwin~2.0 tasks under clean-to-random evaluation. In the order shown in Figure~\ref{fig:gpm_attention}, they are \texttt{grab\_roller}, \texttt{blocks\_ranking\_size}, \texttt{open\_laptop}, \texttt{rotate\_qrcode}, \texttt{lift\_pot}, \texttt{place\_shoe}, \texttt{move\_pillbottle\_pad}, and \texttt{adjust\_bottle}.

\subsection{Paired Task Execution}
\label{app:paired_task_execution}
We qualitatively compare VLM-guided Steer-S1 with OpenWAM across five selected RoboTwin tasks, using matched randomized initial scenes and identical task instructions. Both policies use ten denoising steps and execute 32-action chunks, with a limit of 400 actions per episode. The baseline uses the released OpenWAM-Alpha-Sim-RoboTwin-Clean2Random checkpoint.

\begin{figure*}[htbp]
  \centering
  \includegraphics[width=0.9\textwidth]{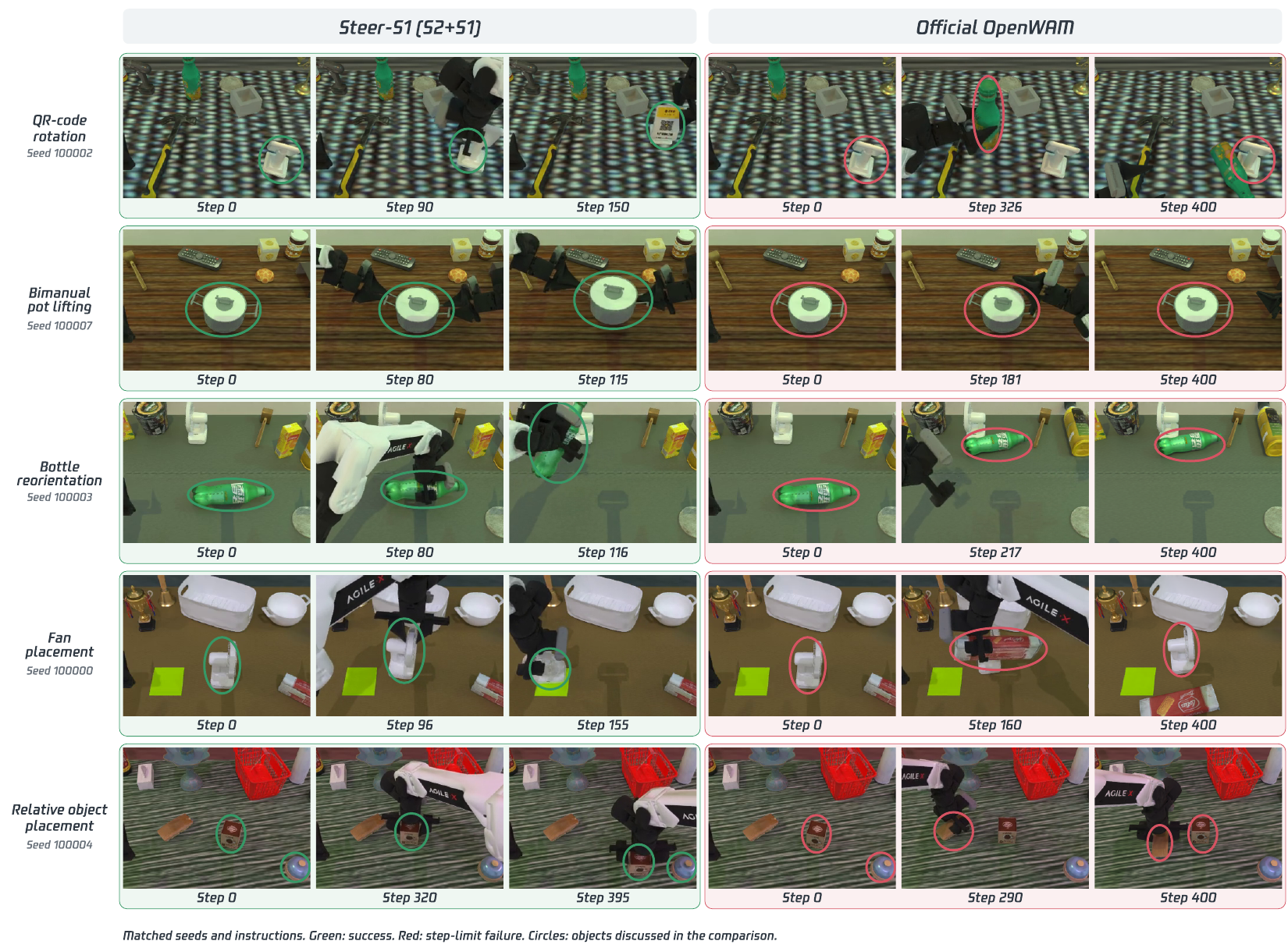}
  \caption{Paired executions of VLM-guided Steer-S1 and OpenWAM on randomized RoboTwin scenes. Each pair uses the same scene seed and task instruction. Green and red borders indicate episode success and failure, respectively. Circles highlight relevant objects, including distractors manipulated by OpenWAM. Frame labels indicate the cumulative number of executed control actions.}
  \label{fig:paired-task-execution}
\end{figure*}

Figure~\ref{fig:paired-task-execution} illustrates differences in target selection and task execution. Steer-S1 reorients the QR-code sign, whereas OpenWAM manipulates distractors, including the green bottle, leaving the sign unchanged. In the pot-lifting task, Steer-S1 coordinates both grippers to lift the pot, while OpenWAM leaves it on the table. For bottle adjustment, Steer-S1 grasps and lifts the bottle; OpenWAM instead pushes it toward the back of the table, leaving it horizontal. In fan placement, Steer-S1 places the fan on the colored pad, whereas OpenWAM grasps the adjacent red-and-white box. Finally, Steer-S1 places the coffee box to the left of the bell, while OpenWAM initially attempts to manipulate the coffee box but subsequently switches to the neighboring bread and fails to complete the requested placement.

\begin{figure*}[t]
  \centering
  \includegraphics[width=0.85\textwidth]{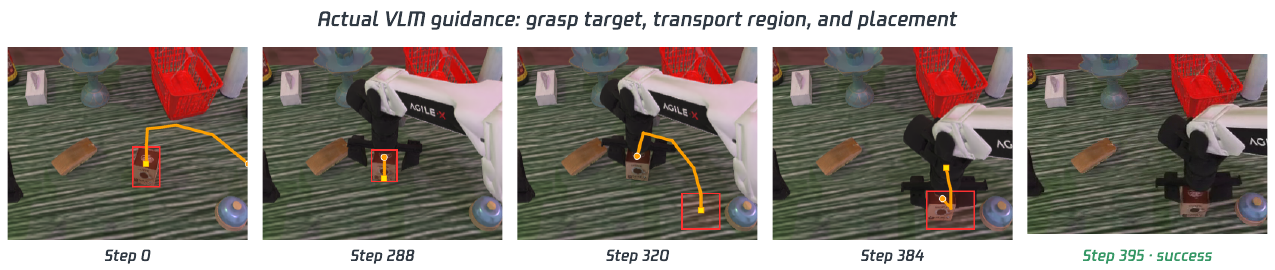}
  \caption{VLM guidance during relative object placement (seed 100004), followed by the successful terminal observation. Red boxes indicate the current target object or destination, and the orange trajectory guides the right arm. The first four panels show head-camera crops of the recorded guidance inputs supplied to Steer-S1; no trajectories are reconstructed for visualization.}
  \label{fig:placement-guidance}
\end{figure*}

These examples illustrate how VLM guidance can specify interaction targets and spatial intent: bounding boxes identify the relevant object or destination, while coarse trajectories indicate the intended motion. Figure~\ref{fig:placement-guidance} provides a concrete example during relative object placement. The guidance first identifies the coffee box for grasping, then shifts to a destination region to the left of the bell, followed by successful placement. 

\section{Real-World Experimental Details}
\label{sec:app_realworld}

\subsection{Hardware and Control Setup}
We use an XTrainer2 bimanual robot equipped with one head camera and two wrist cameras. The three RGB views are combined into a $320\times384$ image (width $\times$ height): the head view occupies the upper $320\times256$ region, and two $160\times128$ wrist views are arranged side by side below it.

For each arm, the recorded state contains the Cartesian end-effector position, an orientation quaternion in $(q_x,q_y,q_z,q_w)$ order, and the gripper opening. The resulting 16-dimensional state is converted to a 20-dimensional bimanual end-effector representation and mapped into the model's shared 80-dimensional representation. Demonstrations are sampled at 10\,Hz, and each action target is the end-effector state in the subsequent frame.

\subsection{Demonstration Data and Adaptation}
\label{app:xtrainer_adaptation}
Table~\ref{tab:rw_demos} summarizes seven demonstration collections for the eight XTrainer2 evaluation tasks. Six collections contain task-specific demonstrations for the four standalone manipulation tasks and the two reasoning tasks. The seventh contains 50 episodes of generic object-to-box pick-and-place. Both in-context learning tasks share this collection for adaptation. It contains no demonstrations of the placement rules evaluated in \textit{Shuffled Layout} or \textit{Category Matching}.

For each collection, we split demonstrations into training and validation sets at an episode-level ratio of 95/5 using random seed 42. During multitask fine-tuning, the policy is conditioned on subtask instructions, with bounding-box and trajectory guidance independently included with probability 0.7. End-effector normalization statistics are shared across all training tasks. We initialize the policy from our steerability-pretrained checkpoint and fine-tune it for 15 epochs using a learning rate of $10^{-4}$ and a global batch size of 192.

\begin{table}[!htbp]
  \centering
  \small
  \caption{Recorded XTrainer2 demonstration episodes before the 95/5 training--validation split. \textit{Pick-and-Place (Box)} provides the shared manipulation skill for \textit{Shuffled Layout} and \textit{Category Matching}.}
  \label{tab:rw_demos}
  \begin{tabular}{@{}lr@{\hspace{2em}}lr@{}}
    \toprule
    Task / Skill & Episodes & Task / Skill & Episodes \\
    \midrule
    Pack Phone       & 300 & Flip the Switch & 150 \\
    Stack Bowls      & 150 & Tic-Tac-Toe     & 100 \\
    Transfer Pipette & 200 & Solve and Act   & 60  \\
    Pick-and-Place (Box) & 50 & \textbf{Total} & \textbf{1,010} \\
    \bottomrule
  \end{tabular}
\end{table}

\subsection{Task Definitions and Success Criteria}
We report normalized progress for Pack Phone and full-task success rate for the remaining seven tasks. Table~\ref{tab:rw_criteria} summarizes the scoring criteria.

\paragraph{Phone-packing progress.}
Pack Phone consists of three sequential stages: picking up the phone, placing it inside the box, and closing the lid with the phone inside. Let $q_i\in\{0,1,2,3\}$ denote the number of consecutive stages completed in rollout $i$. Each stage earns one point only after all preceding stages have been completed, and repeated completion earns no additional credit. For $N$ rollouts, normalized progress is
\begin{equation}
  P=\frac{100}{3N}\sum_{i=1}^{N}q_i.
  \label{eq:rw_phone}
\end{equation}
Each condition contains 20 rollouts and therefore has a maximum of 60 stage points.

\paragraph{Full-task success.}
For each remaining task, a rollout succeeds only if it satisfies the complete criterion in Table~\ref{tab:rw_criteria}. Let $s_i\in\{0,1\}$ indicate success in rollout $i$. The success rate is
\begin{equation}
  \mathrm{SR}=\frac{100}{N}\sum_{i=1}^{N}s_i,
  \label{eq:rw_sr}
\end{equation}
with $N=20$ for each evaluation setting.

\begin{table}[!htbp]
  \centering
  \small
  \caption{Scoring criteria for the eight real-world tasks. Pack Phone uses normalized progress; all other tasks use full-task success rate.}
  \label{tab:rw_criteria}
  \begin{tabularx}{\linewidth}{@{}lX@{}}
    \toprule
    Task & Scoring criterion \\
    \midrule
    Pack Phone
      & Sequential pickup, placement, and lid closure, scored using Eq.~\eqref{eq:rw_phone}. \\
    Stack Bowls
      & Both target bowls are placed in the required stack. \\
    Transfer Pipette
      & Both targets are transferred to their designated positions. \\
    Flip the Switch
      & The designated power-strip switch is turned off. \\
    Tic-Tac-Toe
      & All robot moves are legal, and the completed game ends in a robot win or a draw. \\
    Solve and Act
      & The selected number or symbol makes the equation true, and the corresponding physical action is completed. \\
    Shuffled Layout
      & After the objects and boxes are rearranged, all three objects are in their respective demonstrated boxes. \\
    Category Matching
      & All three right-side counterparts of the demonstrated left-side objects are in the box used by the human. \\
    \bottomrule
  \end{tabularx}
\end{table}

\subsection{Evaluation Conditions and System~2 Protocol}
\label{app:xtrainer_s2_protocol}
The four manipulation tasks---Pack Phone, Stack Bowls, Transfer Pipette, and Flip the Switch---are evaluated using standalone policies without System 2. Each method is evaluated over 20 rollouts per task and condition. For the two reasoning and two in-context learning tasks, we compare $\pi_{0.5}$, OpenWAM-$\alpha$, and \SteerModel{} (S2+S1) over 20 rollouts per task and configuration. In all four tasks, \textbf{GPT-6.2 Sol} serves as System~2 with \texttt{low} reasoning effort.

\paragraph{Standalone evaluation.}
All policies use the same three conditions. \emph{Clean} follows the training distribution. \emph{Distractor} adds non-target objects to the clean scene, and \emph{Light} changes the illumination. The target and instructed operation stay the same across conditions.

For each task and policy, we report Clean separately and compute \emph{Hard} as
\begin{equation}
  M_{\mathrm{Hard}} = \frac{M_{\mathrm{distractor}} + M_{\mathrm{light}}}{2},
  \label{eq:rw_hard}
\end{equation}
where $M$ is normalized progress for Pack Phone and success rate for the other tasks. Distractor and Light each have 20 rollouts. Across the two conditions, Pack Phone has 120 possible stage points, and each other standalone task has 40 possible successes.

\begin{figure}[t]
    \centering
    \includegraphics[width=\linewidth]{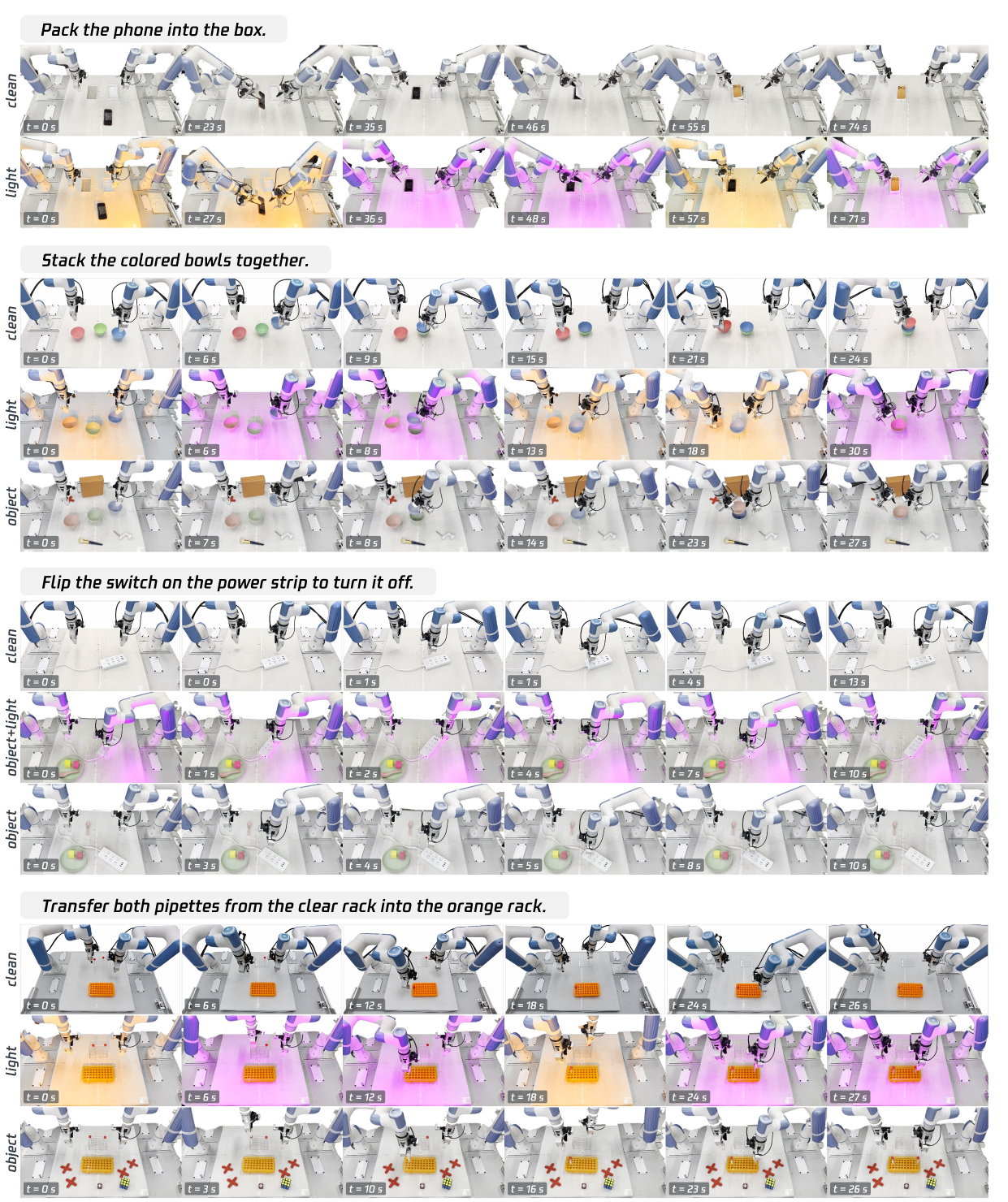}
    \caption{\textbf{Standalone manipulation rollouts on XTrainer2.} Qualitative trajectories of Steer-S1 (S1) across clean, altered-lighting, and distractor-object conditions on the four standalone real-world manipulation tasks.}
    \label{fig:rw_standalone_rollouts}
\end{figure}

\begin{figure}[t]
    \centering
    \includegraphics[width=\linewidth]{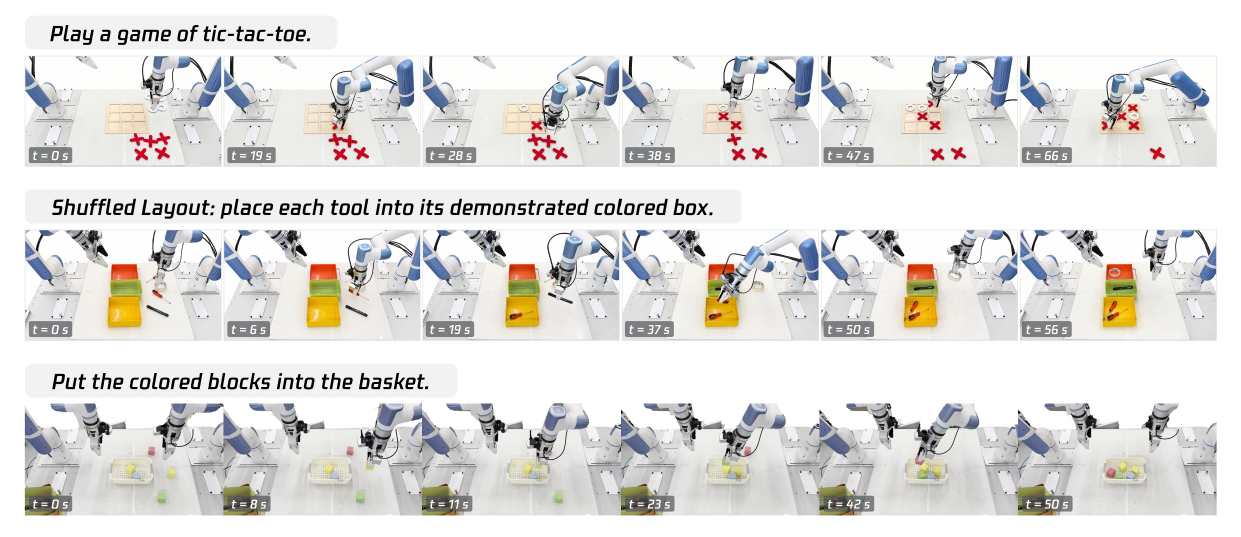}
    \caption{\textbf{Reasoning and in-context learning rollouts on XTrainer2.} Qualitative trajectories of Steer-S1 (S2+S1) guided by System~2 on real-world reasoning and multi-object placement tasks.}
    \label{fig:rw_guided_rollouts}
\end{figure}

\paragraph{Human demonstrations for in-context learning.}
Each trial starts with a human demonstration. In Shuffled Layout, the demonstration establishes three object--box pairs. The robot is evaluated after both the objects and boxes have changed position. In Category Matching, the demonstration establishes the three target categories and a shared destination box. The robot acts on the objects to the right of the box. We score the entire set of three placements as one trial in both settings.

\paragraph{System~2 control for Tic-Tac-Toe.}
The robot plays first and uses its right arm to place red X pieces against a human opponent playing white O. At each decision, the VLM receives the current and previous head- and right-wrist-camera views, the corresponding gripper opening and fingertip height, and the six most recent decisions. It interprets the board state and selects one of three actions: grasp a piece, place it in a target square, or hold and observe. Grasping and placement decisions include a target bounding box and a right-arm trajectory.

Updated observations allow the VLM to detect missed grasps or dropped pieces and request recovery actions. \SteerModel{} predicts 32-action chunks; the controller executes the first 24 actions for grasping and typically all 32 for placement. Actions within each segment are executed at 10\,Hz, with a separate planning interval between segments. When either player forms a line of three pieces or the board is full, the VLM switches to observation. Success is determined from the physical move sequence and final board state.

\subsection{Per-Task Results}
Table~\ref{tab:rw_counts} reports condition-wise results for the four standalone manipulation tasks and full-task success rates for the four guided tasks.

\begin{table}[!htbp]
  \centering
  \small
  \caption{Real-world manipulation by task and evaluation condition. Values are percentages. Shading and bold mark the best result in each column.}
  \label{tab:rw_counts}
  \begin{minipage}{0.92\linewidth}
  \centering
  \setlength{\tabcolsep}{3pt}
  \renewcommand{\arraystretch}{0.92}
  \setlength{\aboverulesep}{1.2pt}
  \setlength{\belowrulesep}{1.5pt}
  \begin{tabular*}{\linewidth}{@{\extracolsep{\fill}}lrrrrrrrr@{}}
    \toprule
    & \multicolumn{4}{c}{Pack Phone\textsuperscript{*}} & \multicolumn{4}{c}{Stack Bowls} \\
    \cmidrule(lr){2-5}\cmidrule(l){6-9}
    Policy & Clean & Object & Light & Hard & Clean & Object & Light & Hard \\
    \midrule
    $\pi_{0.5}$ & 58.3 & 50.0 & 41.7 & 45.8 & 85.0 & 65.0 & 60.0 & 62.5 \\
    OpenWAM-$\alpha$ & 70.0 & 53.3 & 48.3 & 50.8 & 90.0 & 60.0 & 60.0 & 60.0 \\
    \SteerModel{} (S1) & \cellcolor{linecolor2}\textbf{81.7} & \cellcolor{linecolor2}\textbf{63.3} & \cellcolor{linecolor2}\textbf{71.7} & \cellcolor{linecolor2}\textbf{67.5} & \cellcolor{linecolor2}\textbf{100.0} & \cellcolor{linecolor2}\textbf{80.0} & \cellcolor{linecolor2}\textbf{75.0} & \cellcolor{linecolor2}\textbf{77.5} \\
    \midrule
    & \multicolumn{4}{c}{Transfer Pipette} & \multicolumn{4}{c}{Flip the Switch} \\
    \cmidrule(lr){2-5}\cmidrule(l){6-9}
    Policy & Clean & Object & Light & Hard & Clean & Object & Light & Hard \\
    \midrule
    $\pi_{0.5}$ & 60.0 & 40.0 & 35.0 & 37.5 & 40.0 & 25.0 & 30.0 & 27.5 \\
    OpenWAM-$\alpha$ & 70.0 & 55.0 & 40.0 & 47.5 & 50.0 & 35.0 & 40.0 & 37.5 \\
    \SteerModel{} (S1) & \cellcolor{linecolor2}\textbf{80.0} & \cellcolor{linecolor2}\textbf{60.0} & \cellcolor{linecolor2}\textbf{50.0} & \cellcolor{linecolor2}\textbf{55.0} & \cellcolor{linecolor2}\textbf{65.0} & \cellcolor{linecolor2}\textbf{55.0} & \cellcolor{linecolor2}\textbf{45.0} & \cellcolor{linecolor2}\textbf{50.0} \\
    \bottomrule
  \end{tabular*}

  \smallskip
  \begin{tabular*}{\linewidth}{@{\extracolsep{\fill}}lcccc@{}}
    \toprule
    & \multicolumn{2}{c}{Reasoning} & \multicolumn{2}{c}{In-Context Learning} \\
    \cmidrule(lr){2-3}\cmidrule(l){4-5}
    System & Tic-Tac-Toe & Solve and Act & Shuffled Layout & Category Matching \\
    \midrule
    $\pi_{0.5}$ & 0.0 & 15.0 & 25.0 & 5.0 \\
    OpenWAM-$\alpha$ & 0.0 & 10.0 & 20.0 & 0.0 \\
    \SteerModel{} (S2+S1) & \cellcolor{linecolor2}\textbf{85.0} & \cellcolor{linecolor2}\textbf{95.0} & \cellcolor{linecolor2}\textbf{100.0} & \cellcolor{linecolor2}\textbf{90.0} \\
    \bottomrule
  \end{tabular*}

  \smallskip
  {\footnotesize\raggedright
  \textsuperscript{*}Pack Phone reports normalized stage progress. All other tasks report full-task success rate.
  Hard is the mean of the Object and Light results, weighted equally. Object denotes added distractors in our evaluation.}
  \end{minipage}
\end{table}

\begin{figure}[t]
    \centering
    \includegraphics[width=0.95\linewidth]{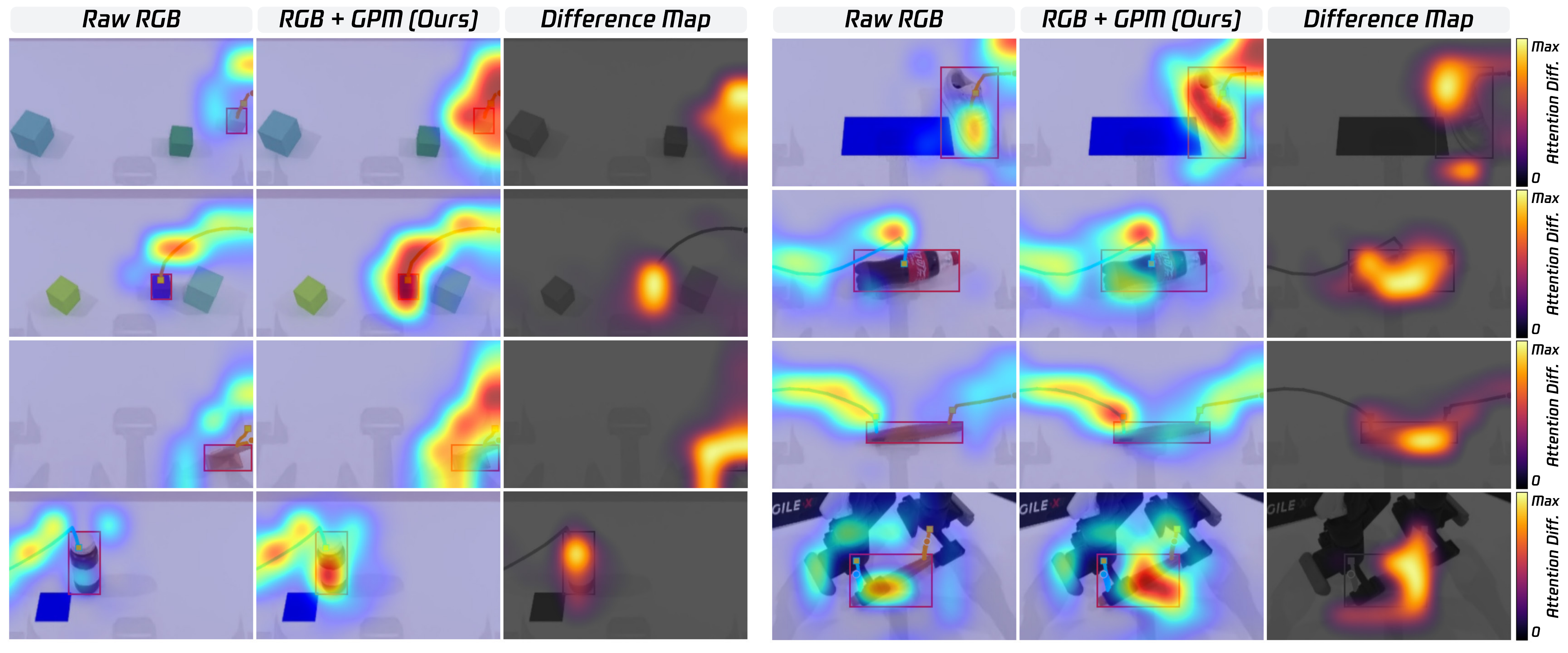}
    \caption{\textbf{Additional attention visualizations.}
    With identical input guidance, GPM yields greater action-expert attention to target boxes and trajectories than Raw RGB supervision.}
    \label{fig:gpm_attention_appendix}
\end{figure}



\begin{figure*}[!htbp]
    \centering
    \includegraphics[width=0.95\textwidth]{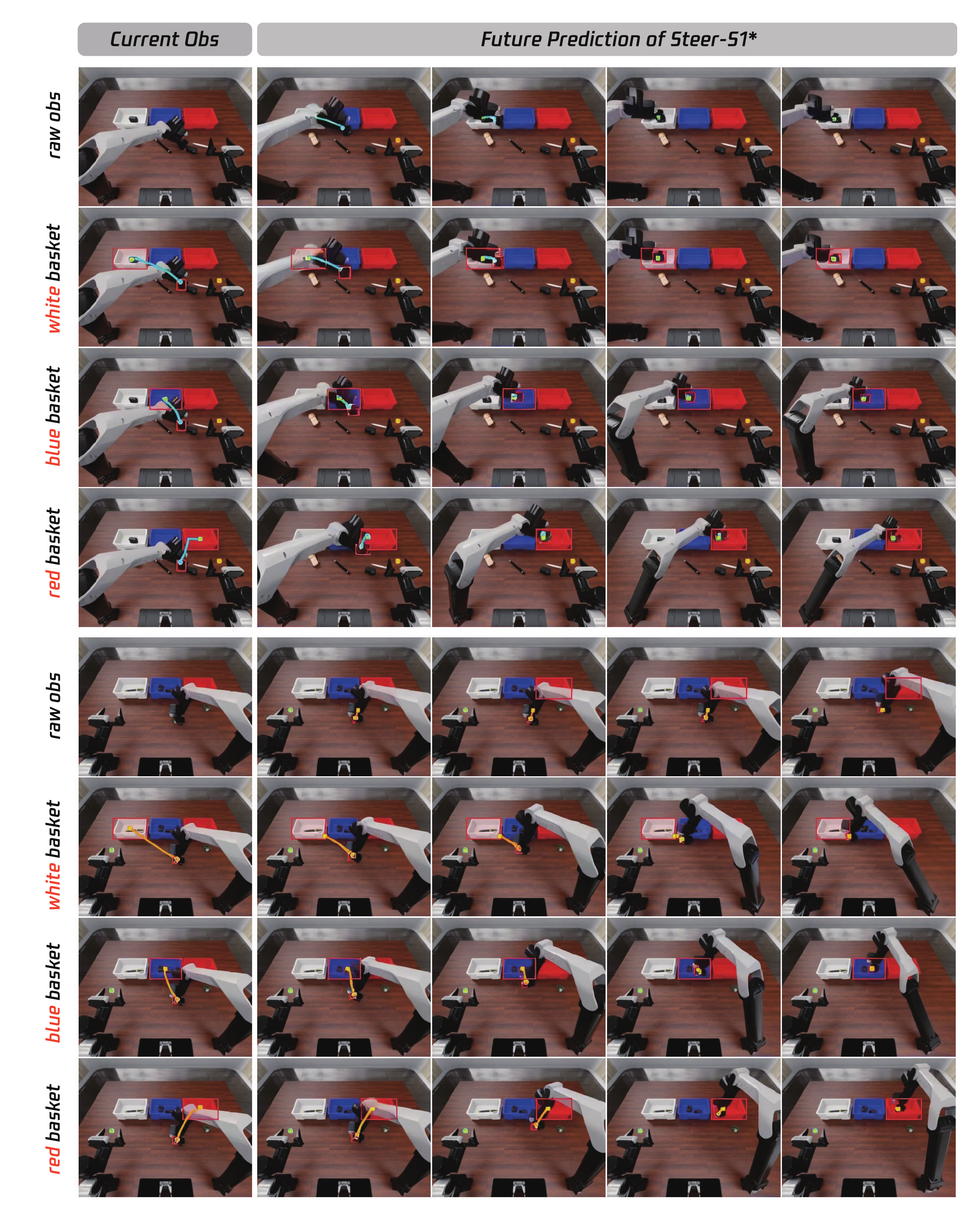}
    \caption{\textbf{Visual-prompt steering on RoboDojo.} Future visual predictions of Steer-S1 under different target-box and trajectory prompts. $^{*}$ denotes Steer-S1 fine-tuned on the RoboDojo dataset.}
    \label{fig:dojo_appendix}
\end{figure*}

\begin{figure*}[!htbp]
    \centering
    \includegraphics[width=0.95\textwidth]{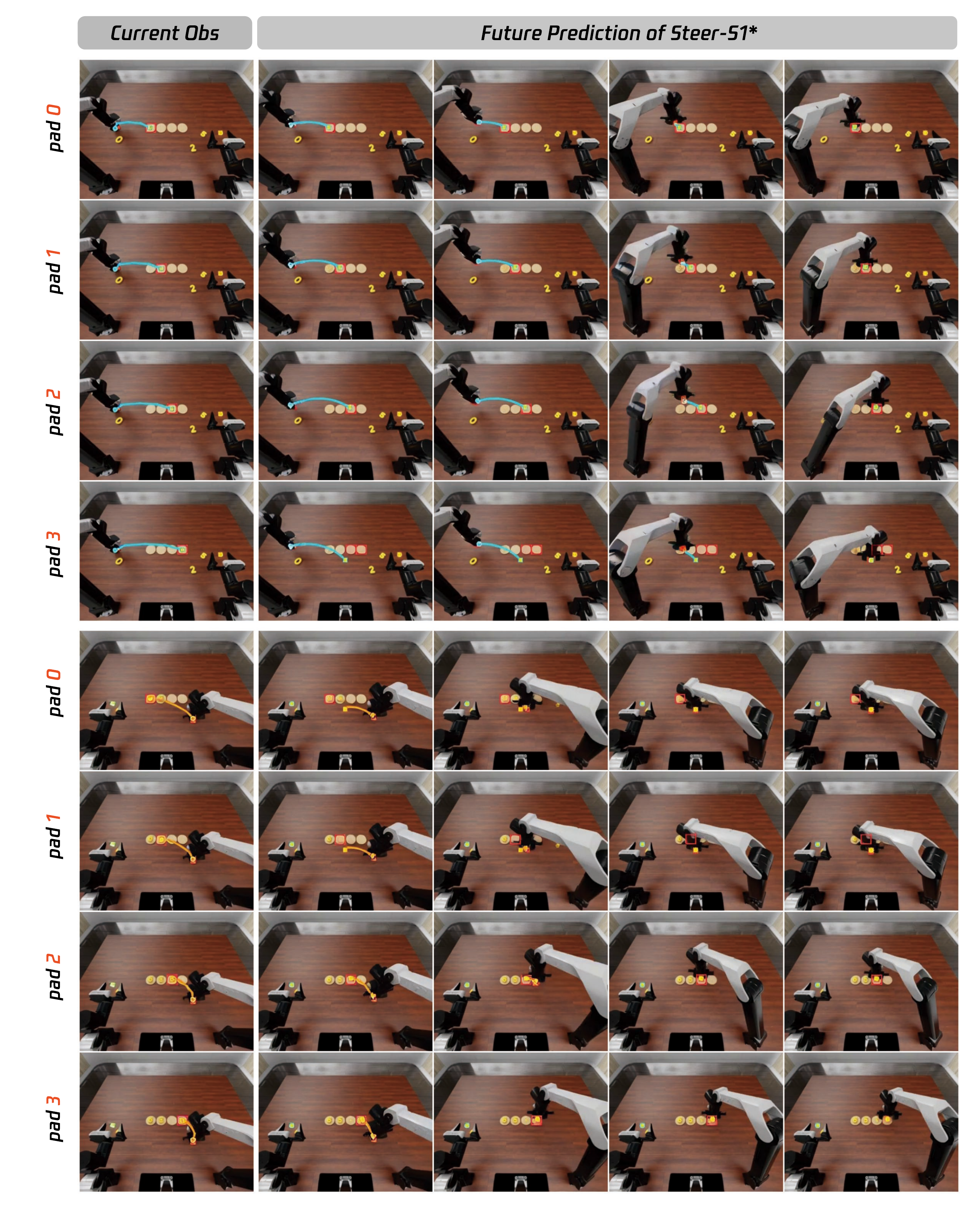}
    \caption{\textbf{More examples of visual-prompt steering on RoboDojo.} $^{*}$ denotes Steer-S1 fine-tuned on the RoboDojo dataset.}
    \label{fig:dojo_appendix2}
\end{figure*}

\begin{figure*}[!htbp]
    \centering
    \includegraphics[width=0.95\textwidth]{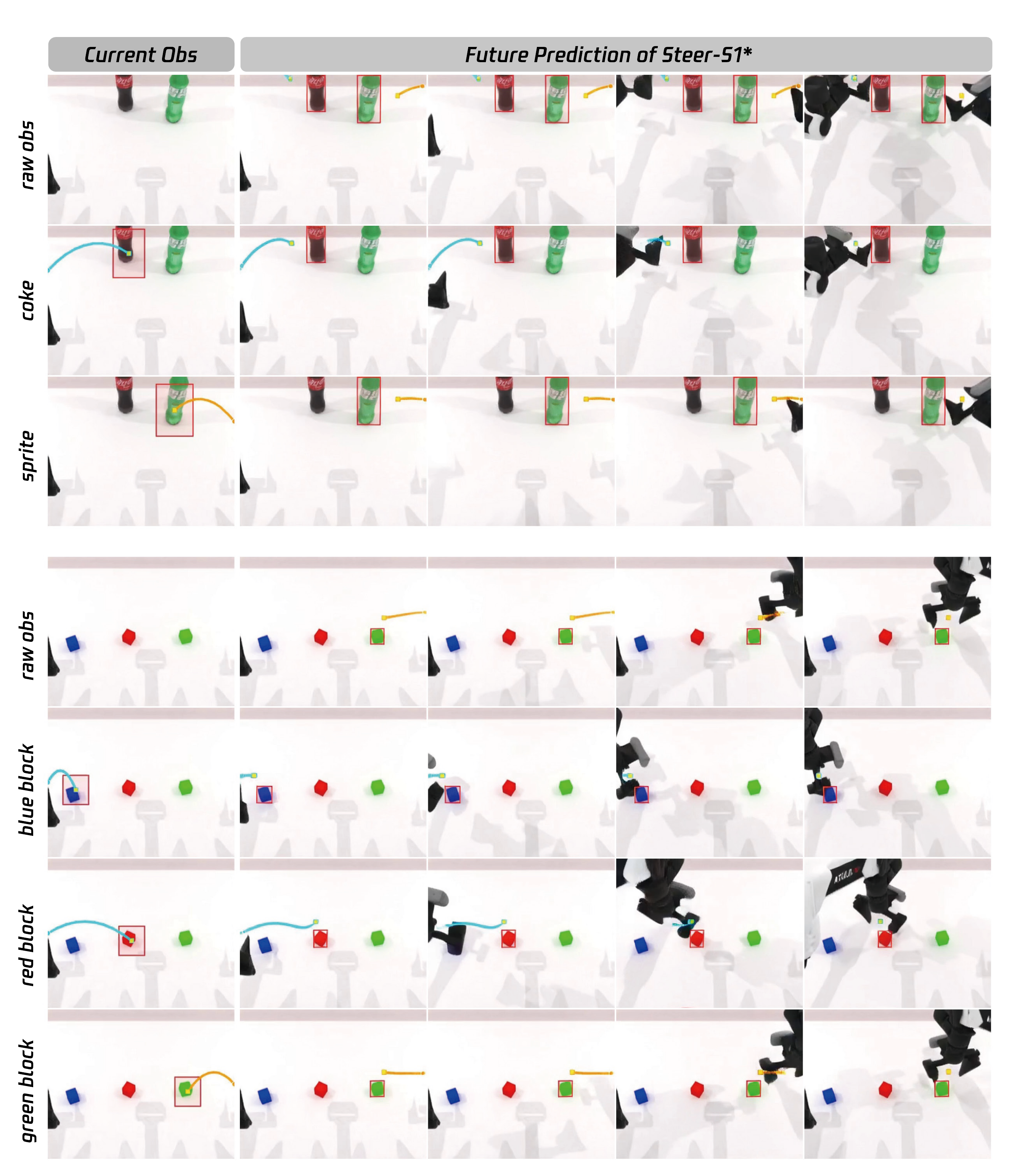}
    \caption{\textbf{Visual-prompt steering on RoboTwin.} Results on the \textit{Pick Dual Bottles} and \textit{Blocks Ranking RGB} tasks. $^{*}$ denotes Steer-S1 fine-tuned on the RoboTwin-Clean dataset.}
    \label{fig:robotwin_appendix}
\end{figure*}

\begin{figure*}[!htbp]
    \centering
    \includegraphics[width=0.95\textwidth]{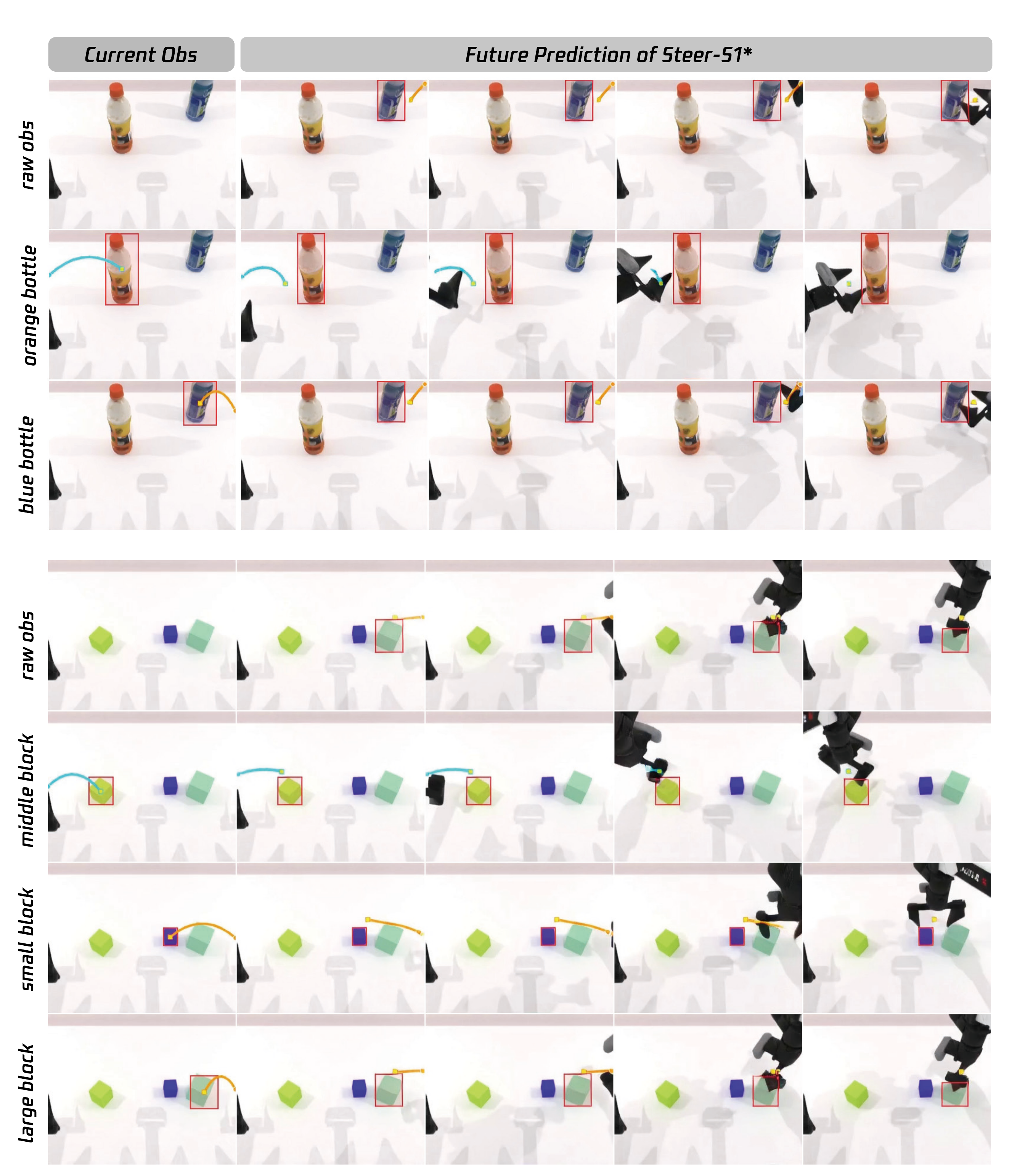}
    \caption{\textbf{More examples of visual-prompt steering on RoboTwin.} $^{*}$ denotes Steer-S1 fine-tuned on the RoboTwin-Clean dataset.}
    \label{fig:robotwin_appendix2}
\end{figure*}

\clearpage
\begin{table}[p]
\centering
\caption{Per-task success rates (\%) on RoboTwin 2.0 after adaptation to clean demonstrations.}
\label{tab:robotwin_per_task}
\fontsize{8}{9.4}\selectfont
\setlength{\tabcolsep}{2pt}
\renewcommand{\arraystretch}{1.14}
\begin{tabular*}{0.96\linewidth}{@{\extracolsep{\fill}}lrrrrrrrrrrrrrr@{}}
\toprule
 & \multicolumn{2}{c}{$\pi_{0.5}$} & \multicolumn{2}{c}{StarVLA} & \multicolumn{2}{c}{FastWAM} & \multicolumn{2}{c}{Xiaomi-R0} & \multicolumn{2}{c}{UniWAM} & \multicolumn{2}{c}{\shortstack{\SteerModel{}\\(S1)}} & \multicolumn{2}{c}{\shortstack{\SteerModel{}\\(S2+S1)}} \\
\cmidrule(lr){2-3} \cmidrule(lr){4-5} \cmidrule(lr){6-7} \cmidrule(lr){8-9} \cmidrule(lr){10-11} \cmidrule(lr){12-13} \cmidrule(lr){14-15}
Task & Easy & Hard & Easy & Hard & Easy & Hard & Easy & Hard & Easy & Hard & Easy & Hard & Easy & Hard \\
\midrule
Adjust Bottle & \cellcolor{linecolor2}99 & \cellcolor{linecolor2}77 & 84 & 0 & \cellcolor{linecolor2}99 & 0 & \cellcolor{linecolor2}\textbf{100} & 9 & 72 & 71 & 96 & 38 & \cellcolor{linecolor2}\textbf{100} & \cellcolor{linecolor2}\textbf{98} \\
Beat Block Hammer & \cellcolor{linecolor2}93 & 23 & 75 & 2 & 82 & 0 & 51 & 16 & 65 & 55 & \cellcolor{linecolor2}\textbf{100} & \cellcolor{linecolor2}\textbf{68} & \cellcolor{linecolor2}\textbf{100} & \cellcolor{linecolor2}60 \\
Blocks Ranking RGB & 72 & 44 & 39 & 2 & 81 & 0 & 57 & 8 & 64 & \cellcolor{linecolor2}66 & \cellcolor{linecolor2}94 & 54 & \cellcolor{linecolor2}\textbf{98} & \cellcolor{linecolor2}\textbf{88} \\
Blocks Ranking Size & 45 & 21 & 14 & 0 & 52 & 0 & 19 & 1 & 36 & \cellcolor{linecolor2}37 & \cellcolor{linecolor2}64 & 22 & \cellcolor{linecolor2}\textbf{84} & \cellcolor{linecolor2}\textbf{53} \\
Click Alarmclock & 65 & 50 & 60 & 0 & \cellcolor{linecolor2}99 & 60 & 97 & 58 & \cellcolor{linecolor2}\textbf{100} & \cellcolor{linecolor2}91 & \cellcolor{linecolor2}\textbf{100} & 78 & \cellcolor{linecolor2}\textbf{100} & \cellcolor{linecolor2}\textbf{100} \\
Click Bell & 31 & 35 & 75 & 7 & \cellcolor{linecolor2}95 & 7 & \cellcolor{linecolor2}\textbf{100} & 57 & \cellcolor{linecolor2}\textbf{100} & \cellcolor{linecolor2}\textbf{98} & \cellcolor{linecolor2}\textbf{100} & 80 & \cellcolor{linecolor2}\textbf{100} & \cellcolor{linecolor2}91 \\
Dump Bin Bigbin & 92 & 84 & 54 & 4 & \cellcolor{linecolor2}94 & 0 & \cellcolor{linecolor2}94 & 49 & \cellcolor{linecolor2}\textbf{96} & \cellcolor{linecolor2}\textbf{94} & \cellcolor{linecolor2}94 & 52 & 88 & \cellcolor{linecolor2}90 \\
Grab Roller & \cellcolor{linecolor2}99 & \cellcolor{linecolor2}97 & 94 & 44 & \cellcolor{linecolor2}\textbf{100} & 2 & \cellcolor{linecolor2}99 & 12 & \cellcolor{linecolor2}\textbf{100} & \cellcolor{linecolor2}\textbf{100} & \cellcolor{linecolor2}\textbf{100} & 68 & \cellcolor{linecolor2}\textbf{100} & 81 \\
Handover Block & 30 & 12 & 6 & 0 & 66 & 0 & 31 & 1 & 24 & 17 & \cellcolor{linecolor2}98 & \cellcolor{linecolor2}42 & \cellcolor{linecolor2}\textbf{100} & \cellcolor{linecolor2}\textbf{51} \\
Handover Mic & \cellcolor{linecolor2}\textbf{98} & 6 & 66 & 1 & \cellcolor{linecolor2}\textbf{98} & 0 & 92 & 6 & 89 & \cellcolor{linecolor2}\textbf{80} & \cellcolor{linecolor2}96 & \cellcolor{linecolor2}46 & 84 & 37 \\
Hanging Mug & 17 & 14 & 1 & 0 & 14 & 0 & 16 & 6 & 16 & 15 & \cellcolor{linecolor2}48 & \cellcolor{linecolor2}20 & \cellcolor{linecolor2}\textbf{51} & \cellcolor{linecolor2}\textbf{28} \\
Lift Pot & \cellcolor{linecolor2}98 & 35 & 68 & 0 & 91 & 0 & 67 & 1 & \cellcolor{linecolor2}\textbf{100} & \cellcolor{linecolor2}\textbf{91} & \cellcolor{linecolor2}\textbf{100} & 20 & \cellcolor{linecolor2}\textbf{100} & \cellcolor{linecolor2}73 \\
Move Can Pot & 60 & 10 & 33 & 0 & \cellcolor{linecolor2}\textbf{96} & 0 & 63 & 7 & 46 & \cellcolor{linecolor2}45 & \cellcolor{linecolor2}\textbf{96} & 38 & \cellcolor{linecolor2}93 & \cellcolor{linecolor2}\textbf{54} \\
Move Pillbottle Pad & 46 & 32 & 40 & 0 & 92 & 0 & 65 & 3 & 78 & \cellcolor{linecolor2}71 & \cellcolor{linecolor2}98 & 38 & \cellcolor{linecolor2}\textbf{100} & \cellcolor{linecolor2}\textbf{74} \\
Move Playingcard Away & 84 & 65 & 62 & 0 & 94 & 0 & 77 & 12 & 90 & \cellcolor{linecolor2}\textbf{92} & \cellcolor{linecolor2}\textbf{100} & \cellcolor{linecolor2}70 & \cellcolor{linecolor2}98 & \cellcolor{linecolor2}70 \\
Move Stapler Pad & 20 & 18 & 14 & 0 & 33 & 0 & 16 & 0 & 58 & \cellcolor{linecolor2}53 & \cellcolor{linecolor2}\textbf{83} & 30 & \cellcolor{linecolor2}81 & \cellcolor{linecolor2}\textbf{58} \\
Open Laptop & \cellcolor{linecolor2}93 & 68 & 22 & 2 & 84 & 0 & 90 & 24 & 90 & \cellcolor{linecolor2}\textbf{74} & 86 & 40 & \cellcolor{linecolor2}\textbf{94} & \cellcolor{linecolor2}73 \\
Open Microwave & \cellcolor{linecolor2}86 & \cellcolor{linecolor2}\textbf{59} & 10 & 1 & 17 & 0 & 45 & 16 & 76 & \cellcolor{linecolor2}43 & \cellcolor{linecolor2}\textbf{90} & 10 & 71 & 21 \\
Pick Diverse Bottles & 66 & 42 & 43 & 15 & 72 & 0 & 47 & 12 & \cellcolor{linecolor2}76 & \cellcolor{linecolor2}77 & \cellcolor{linecolor2}\textbf{82} & 70 & 74 & \cellcolor{linecolor2}\textbf{83} \\
Pick Dual Bottles & 72 & 57 & 60 & 20 & 87 & 1 & 56 & 28 & 92 & \cellcolor{linecolor2}84 & \cellcolor{linecolor2}\textbf{100} & 78 & \cellcolor{linecolor2}98 & \cellcolor{linecolor2}\textbf{88} \\
Place A2B Left & 71 & 49 & 24 & 0 & 69 & 0 & 45 & 6 & 65 & \cellcolor{linecolor2}64 & \cellcolor{linecolor2}84 & 52 & \cellcolor{linecolor2}\textbf{100} & \cellcolor{linecolor2}\textbf{74} \\
Place A2B Right & 68 & 39 & 25 & 1 & 60 & 1 & 36 & 2 & \cellcolor{linecolor2}85 & \cellcolor{linecolor2}\textbf{80} & 84 & 52 & \cellcolor{linecolor2}\textbf{94} & \cellcolor{linecolor2}60 \\
Place Bread Basket & 63 & 60 & 82 & 5 & 87 & 0 & 54 & 23 & 84 & \cellcolor{linecolor2}\textbf{80} & \cellcolor{linecolor2}94 & \cellcolor{linecolor2}72 & \cellcolor{linecolor2}\textbf{98} & 71 \\
Place Bread Skillet & 76 & 47 & 79 & 2 & 85 & 0 & 63 & 11 & 81 & \cellcolor{linecolor2}67 & \cellcolor{linecolor2}\textbf{98} & 64 & \cellcolor{linecolor2}94 & \cellcolor{linecolor2}\textbf{80} \\
Place Burger Fries & 82 & \cellcolor{linecolor2}86 & 85 & 11 & \cellcolor{linecolor2}97 & 0 & 85 & 27 & 94 & 75 & 92 & \cellcolor{linecolor2}\textbf{92} & \cellcolor{linecolor2}\textbf{98} & 74 \\
Place Can Basket & 56 & 10 & 4 & 0 & \cellcolor{linecolor2}\textbf{77} & 0 & 52 & 7 & 36 & 34 & \cellcolor{linecolor2}72 & \cellcolor{linecolor2}58 & 70 & \cellcolor{linecolor2}\textbf{61} \\
Place Cans Plasticbox & 31 & 73 & 95 & 2 & \cellcolor{linecolor2}98 & 0 & 10 & 31 & 97 & \cellcolor{linecolor2}85 & \cellcolor{linecolor2}\textbf{100} & \cellcolor{linecolor2}\textbf{92} & \cellcolor{linecolor2}\textbf{100} & 80 \\
Place Container Plate & 92 & 72 & 87 & 3 & \cellcolor{linecolor2}\textbf{100} & 0 & 91 & 59 & 97 & \cellcolor{linecolor2}\textbf{92} & \cellcolor{linecolor2}98 & \cellcolor{linecolor2}\textbf{92} & \cellcolor{linecolor2}\textbf{100} & \cellcolor{linecolor2}88 \\
Place Dual Shoes & 70 & \cellcolor{linecolor2}45 & 30 & 2 & 67 & 0 & 31 & 9 & 87 & \cellcolor{linecolor2}\textbf{76} & \cellcolor{linecolor2}88 & 44 & \cellcolor{linecolor2}\textbf{91} & 30 \\
Place Empty Cup & 96 & 80 & 85 & 0 & 90 & 0 & 92 & 12 & \cellcolor{linecolor2}98 & \cellcolor{linecolor2}\textbf{94} & \cellcolor{linecolor2}\textbf{100} & \cellcolor{linecolor2}92 & \cellcolor{linecolor2}\textbf{100} & 91 \\
Place Fan & 66 & 26 & 30 & 1 & 59 & 0 & 50 & 3 & 76 & \cellcolor{linecolor2}68 & \cellcolor{linecolor2}88 & 42 & \cellcolor{linecolor2}\textbf{91} & \cellcolor{linecolor2}\textbf{83} \\
Place Mouse Pad & 34 & 31 & 11 & 0 & 55 & 0 & 18 & 1 & 59 & \cellcolor{linecolor2}\textbf{55} & \cellcolor{linecolor2}\textbf{92} & 36 & \cellcolor{linecolor2}91 & \cellcolor{linecolor2}51 \\
Place Object Basket & 70 & 29 & 4 & 1 & 82 & 0 & 76 & 15 & 54 & \cellcolor{linecolor2}49 & \cellcolor{linecolor2}\textbf{98} & \cellcolor{linecolor2}\textbf{58} & \cellcolor{linecolor2}84 & \cellcolor{linecolor2}\textbf{58} \\
Place Object Scale & 78 & 38 & 20 & 1 & 83 & 0 & 54 & 2 & 69 & \cellcolor{linecolor2}\textbf{63} & \cellcolor{linecolor2}\textbf{90} & \cellcolor{linecolor2}60 & \cellcolor{linecolor2}84 & 53 \\
Place Object Stand & 85 & 47 & 66 & 0 & \cellcolor{linecolor2}94 & 0 & 84 & 24 & 81 & 77 & \cellcolor{linecolor2}\textbf{98} & \cellcolor{linecolor2}\textbf{82} & 91 & \cellcolor{linecolor2}81 \\
Place Phone Stand & 65 & \cellcolor{linecolor2}37 & 18 & 0 & \cellcolor{linecolor2}85 & 0 & 44 & 11 & 75 & \cellcolor{linecolor2}\textbf{63} & \cellcolor{linecolor2}\textbf{94} & 26 & 74 & \cellcolor{linecolor2}37 \\
Place Shoe & 82 & 50 & 46 & 0 & 87 & 0 & 75 & 29 & 79 & \cellcolor{linecolor2}78 & \cellcolor{linecolor2}98 & 60 & \cellcolor{linecolor2}\textbf{100} & \cellcolor{linecolor2}\textbf{94} \\
Press Stapler & 79 & 63 & 91 & 10 & 90 & 3 & 79 & 21 & \cellcolor{linecolor2}\textbf{98} & \cellcolor{linecolor2}\textbf{95} & \cellcolor{linecolor2}95 & 48 & 84 & \cellcolor{linecolor2}91 \\
Put Bottles Dustbin & 78 & \cellcolor{linecolor2}50 & 11 & 0 & 55 & 0 & 73 & 21 & 44 & 37 & \cellcolor{linecolor2}90 & 26 & \cellcolor{linecolor2}\textbf{98} & \cellcolor{linecolor2}\textbf{60} \\
Put Object Cabinet & 39 & 22 & 29 & 0 & 42 & 0 & 35 & 5 & 40 & 27 & \cellcolor{linecolor2}\textbf{82} & \cellcolor{linecolor2}28 & \cellcolor{linecolor2}74 & \cellcolor{linecolor2}\textbf{34} \\
Rotate QRcode & \cellcolor{linecolor2}\textbf{90} & 21 & 11 & 0 & 81 & 0 & 56 & 1 & 46 & \cellcolor{linecolor2}40 & \cellcolor{linecolor2}\textbf{90} & 16 & \cellcolor{linecolor2}88 & \cellcolor{linecolor2}\textbf{77} \\
Scan Object & 49 & 40 & 63 & 5 & \cellcolor{linecolor2}68 & 0 & 46 & 8 & 42 & 32 & \cellcolor{linecolor2}\textbf{80} & \cellcolor{linecolor2}\textbf{70} & \cellcolor{linecolor2}\textbf{80} & \cellcolor{linecolor2}64 \\
Shake Bottle Horizontally & \cellcolor{linecolor2}99 & \cellcolor{linecolor2}\textbf{100} & 98 & 9 & \cellcolor{linecolor2}\textbf{100} & 9 & \cellcolor{linecolor2}\textbf{100} & 62 & 92 & 70 & \cellcolor{linecolor2}\textbf{100} & 84 & \cellcolor{linecolor2}\textbf{100} & \cellcolor{linecolor2}93 \\
Shake Bottle & \cellcolor{linecolor2}\textbf{100} & \cellcolor{linecolor2}\textbf{100} & \cellcolor{linecolor2}\textbf{100} & 5 & \cellcolor{linecolor2}\textbf{100} & 10 & \cellcolor{linecolor2}99 & 61 & 89 & 70 & \cellcolor{linecolor2}\textbf{100} & \cellcolor{linecolor2}88 & \cellcolor{linecolor2}\textbf{100} & \cellcolor{linecolor2}\textbf{100} \\
Stack Blocks Three & 77 & 25 & 20 & 1 & \cellcolor{linecolor2}89 & 0 & 73 & 7 & 74 & 52 & \cellcolor{linecolor2}\textbf{94} & \cellcolor{linecolor2}62 & \cellcolor{linecolor2}\textbf{94} & \cellcolor{linecolor2}\textbf{84} \\
Stack Blocks Two & 91 & 43 & 53 & 1 & \cellcolor{linecolor2}99 & 0 & 85 & 22 & 91 & 90 & \cellcolor{linecolor2}\textbf{100} & \cellcolor{linecolor2}\textbf{94} & \cellcolor{linecolor2}\textbf{100} & \cellcolor{linecolor2}91 \\
Stack Bowls Three & 81 & 52 & 46 & 0 & 80 & 0 & 78 & 35 & \cellcolor{linecolor2}88 & \cellcolor{linecolor2}\textbf{81} & 78 & \cellcolor{linecolor2}78 & \cellcolor{linecolor2}\textbf{91} & 67 \\
Stack Bowls Two & 94 & 70 & 65 & 0 & 94 & 0 & 93 & 53 & 94 & \cellcolor{linecolor2}\textbf{90} & \cellcolor{linecolor2}96 & 80 & \cellcolor{linecolor2}\textbf{98} & \cellcolor{linecolor2}84 \\
Stamp Seal & 53 & 21 & 12 & 0 & 30 & 0 & 46 & 3 & \cellcolor{linecolor2}87 & \cellcolor{linecolor2}\textbf{70} & 78 & 40 & \cellcolor{linecolor2}\textbf{91} & \cellcolor{linecolor2}60 \\
Turn Switch & 52 & 25 & 16 & 0 & 39 & 3 & 38 & 14 & \cellcolor{linecolor2}\textbf{86} & \cellcolor{linecolor2}\textbf{70} & 44 & \cellcolor{linecolor2}30 & \cellcolor{linecolor2}68 & 28 \\
\midrule
Mean (50 tasks) & 70.66 & 46.00 & 46.52 & 3.16 & 77.76 & 1.92 & 62.86 & 18.22 & 75.12 & \cellcolor{linecolor2}67.56 & \cellcolor{linecolor2}90.40 & 55.60 & \cellcolor{linecolor2}\textbf{90.80} & \cellcolor{linecolor2}\textbf{69.40} \\
\bottomrule
\end{tabular*}
\par\smallskip
\begin{minipage}{0.96\linewidth}\footnotesize Easy and Hard denote clean and randomized evaluation. Baselines are the cotrained entries from the \href{https://robotwin-platform.github.io/leaderboard}{official RoboTwin leaderboard}~\cite{robotwin2026leaderboard}. Green marks the two highest distinct success rates for each task and condition, with the best in bold.\end{minipage}
\end{table}
\clearpage

\clearpage
\begin{table}[p]
\centering
\caption{Per-task success rate (SR, \%) and completion score on RoboDojo simulation.}
\label{tab:robodojo_per_task}
\fontsize{8}{9.4}\selectfont
\setlength{\tabcolsep}{2pt}
\renewcommand{\arraystretch}{1.14}
\begin{tabular*}{0.96\linewidth}{@{\extracolsep{\fill}}lrrrrrrrrrrrr@{}}
\toprule
 & \multicolumn{2}{c}{$\pi_{0.5}$} & \multicolumn{2}{c}{FastWAM} & \multicolumn{2}{c}{OpenWAM-$\alpha$} & \multicolumn{2}{c}{VPP2} & \multicolumn{2}{c}{GPT-6 Astra} & \multicolumn{2}{c}{\SteerModel{} (S2+S1)} \\
\cmidrule(lr){2-3} \cmidrule(lr){4-5} \cmidrule(lr){6-7} \cmidrule(lr){8-9} \cmidrule(lr){10-11} \cmidrule(lr){12-13}
Task & SR & Score & SR & Score & SR & Score & SR & Score & SR & Score & SR & Score \\
\midrule
Arrange Largest Number & 1.33 & 5.13 & 0 & 0.8 & 1.33 & 7.8 & 4 & 11.67 & \cellcolor{linecolor2}\textbf{68} & \cellcolor{linecolor2}\textbf{76} & \cellcolor{linecolor2}37.33 & \cellcolor{linecolor2}54 \\
Arrange Largest Number (Rand.) & 0 & 0.4 & 0 & 0.27 & 0 & 2.07 & 0 & 4.93 & \cellcolor{linecolor2}\textbf{52} & \cellcolor{linecolor2}\textbf{61.4} & \cellcolor{linecolor2}14.67 & \cellcolor{linecolor2}30.73 \\
Build Tower & 24 & 37.73 & 0 & 4.47 & 38.67 & 52.53 & \cellcolor{linecolor2}\textbf{72.67} & \cellcolor{linecolor2}\textbf{79.2} & 2 & 16.4 & \cellcolor{linecolor2}54.67 & \cellcolor{linecolor2}65.3 \\
Classify Objects & 12.67 & 24.67 & 1.33 & 3.1 & 1.33 & 5.53 & 53.33 & 61.63 & \cellcolor{linecolor2}56 & \cellcolor{linecolor2}69 & \cellcolor{linecolor2}\textbf{72} & \cellcolor{linecolor2}\textbf{81.2} \\
Classify Objects by Language & 0 & 0.6 & 0 & 0 & 0 & 1.33 & 2 & 5.27 & \cellcolor{linecolor2}\textbf{30} & \cellcolor{linecolor2}\textbf{46} & \cellcolor{linecolor2}17.33 & \cellcolor{linecolor2}39 \\
Cover Blocks & 13.33 & 19.07 & 0 & 0 & 16.67 & 22.23 & \cellcolor{linecolor2}\textbf{100} & \cellcolor{linecolor2}\textbf{100} & \cellcolor{linecolor2}46 & \cellcolor{linecolor2}49.3 & \cellcolor{linecolor2}\textbf{100} & \cellcolor{linecolor2}\textbf{100} \\
Deposit Coin & 0.67 & 3.2 & 0 & 2.8 & 3.33 & 9.07 & \cellcolor{linecolor2}\textbf{21.33} & \cellcolor{linecolor2}\textbf{26.13} & 2 & 16 & \cellcolor{linecolor2}13.33 & \cellcolor{linecolor2}21.23 \\
Fasten Screws & 2.67 & 15.13 & 0 & 0.4 & 4 & 24.67 & \cellcolor{linecolor2}\textbf{35.33} & \cellcolor{linecolor2}\textbf{63.67} & 16 & 36.4 & \cellcolor{linecolor2}33.33 & \cellcolor{linecolor2}57.67 \\
Fill Egg Holder & \cellcolor{linecolor2}\textbf{0} & 2.23 & \cellcolor{linecolor2}\textbf{0} & 0.73 & \cellcolor{linecolor2}\textbf{0} & 5.8 & \cellcolor{linecolor2}\textbf{0} & \cellcolor{linecolor2}\textbf{10.23} & \cellcolor{linecolor2}\textbf{0} & 5.5 & \cellcolor{linecolor2}\textbf{0} & \cellcolor{linecolor2}6.6 \\
Fill Pen Holder & 7.33 & 23.23 & 0 & 4.07 & 6 & 15.37 & \cellcolor{linecolor2}\textbf{29.33} & \cellcolor{linecolor2}\textbf{50.07} & 0 & 5 & \cellcolor{linecolor2}14.67 & \cellcolor{linecolor2}36 \\
Fold Clothes & 38.67 & 48 & 22.67 & 32 & \cellcolor{linecolor2}\textbf{86.67} & \cellcolor{linecolor2}\textbf{88.27} & \cellcolor{linecolor2}74.67 & \cellcolor{linecolor2}77.6 & 72 & 76.8 & 65.33 & 72.27 \\
Fold Clothes (Rand.) & 9.33 & 16.53 & 1.33 & 2.13 & 24 & 26.67 & \cellcolor{linecolor2}61.33 & 64 & \cellcolor{linecolor2}\textbf{72} & \cellcolor{linecolor2}\textbf{76} & 60 & \cellcolor{linecolor2}65.6 \\
General Pickup & 12 & 12 & 3.33 & 3.33 & 8.67 & 8.67 & 18 & 18 & \cellcolor{linecolor2}\textbf{84} & \cellcolor{linecolor2}\textbf{84} & \cellcolor{linecolor2}62.67 & \cellcolor{linecolor2}62.67 \\
Hang Mugs & 0 & 9.53 & 0 & 2.2 & 10.67 & 29.4 & \cellcolor{linecolor2}\textbf{64} & \cellcolor{linecolor2}\textbf{74.2} & 0 & 0.6 & \cellcolor{linecolor2}62.67 & \cellcolor{linecolor2}72.93 \\
Hang Mugs (Rand.) & \cellcolor{linecolor2}\textbf{0} & 5 & \cellcolor{linecolor2}\textbf{0} & 0 & \cellcolor{linecolor2}\textbf{0} & 3.2 & \cellcolor{linecolor2}\textbf{0} & \cellcolor{linecolor2}\textbf{13.53} & \cellcolor{linecolor2}\textbf{0} & 1.2 & \cellcolor{linecolor2}\textbf{0} & \cellcolor{linecolor2}7 \\
Imitate Sorting Sequence & 0 & 1.6 & 0 & 0.63 & 0.67 & 2.9 & 0 & 2.73 & \cellcolor{linecolor2}\textbf{36} & \cellcolor{linecolor2}\textbf{58.9} & \cellcolor{linecolor2}13.33 & \cellcolor{linecolor2}29.7 \\
Insert Key & \cellcolor{linecolor2}\textbf{0} & 11.9 & \cellcolor{linecolor2}\textbf{0} & 4.3 & \cellcolor{linecolor2}\textbf{0} & 13.7 & \cellcolor{linecolor2}\textbf{0} & \cellcolor{linecolor2}\textbf{15} & \cellcolor{linecolor2}\textbf{0} & \cellcolor{linecolor2}14.4 & \cellcolor{linecolor2}\textbf{0} & \cellcolor{linecolor2}\textbf{15} \\
Insert Tubes & 3.33 & 17.87 & 0 & 3.73 & 6.67 & 26.27 & \cellcolor{linecolor2}\textbf{74.67} & \cellcolor{linecolor2}\textbf{82.93} & 0 & 6 & \cellcolor{linecolor2}21.33 & \cellcolor{linecolor2}46.57 \\
Make Kong & 26.67 & 26.67 & 0 & 0 & \cellcolor{linecolor2}32 & \cellcolor{linecolor2}32 & \cellcolor{linecolor2}\textbf{78.67} & \cellcolor{linecolor2}\textbf{78.67} & 0 & 0 & 25.33 & 25.33 \\
Make Toast & 1.33 & 9.33 & 0 & 2 & 4 & 16 & \cellcolor{linecolor2}\textbf{56} & \cellcolor{linecolor2}\textbf{62} & 0 & 0 & \cellcolor{linecolor2}26.67 & \cellcolor{linecolor2}33.8 \\
Make Toast (Rand.) & 0 & 2.67 & 0 & 0.67 & 1.33 & 9 & \cellcolor{linecolor2}\textbf{22.67} & \cellcolor{linecolor2}\textbf{38} & 0 & 1 & \cellcolor{linecolor2}9.33 & \cellcolor{linecolor2}21.2 \\
Match and Pick from Conveyor & 14 & 14 & 20.67 & 20.67 & 36.67 & 36.67 & \cellcolor{linecolor2}\textbf{86} & \cellcolor{linecolor2}\textbf{86} & 62 & 62 & \cellcolor{linecolor2}76 & \cellcolor{linecolor2}76 \\
Organize Table & 0 & 23.33 & 0 & 7.83 & \cellcolor{linecolor2}13.33 & 62.5 & 7.33 & \cellcolor{linecolor2}63.17 & 0 & 39.5 & \cellcolor{linecolor2}\textbf{26.67} & \cellcolor{linecolor2}\textbf{71.1} \\
Pack Objects into Box & 4 & 22.8 & 0 & 2.87 & \cellcolor{linecolor2}9.33 & 30.67 & \cellcolor{linecolor2}\textbf{10.67} & \cellcolor{linecolor2}\textbf{37.53} & 0 & 11 & \cellcolor{linecolor2}\textbf{10.67} & \cellcolor{linecolor2}32.2 \\
Pick from Conveyor by Image & \cellcolor{linecolor2}1.33 & \cellcolor{linecolor2}1.33 & 0 & 0 & 0 & 0 & 0 & 0 & \cellcolor{linecolor2}\textbf{4} & \cellcolor{linecolor2}\textbf{4} & 0 & 0 \\
Play Stacking Toy & 0 & 0 & 0 & 0 & 0 & 0.13 & \cellcolor{linecolor2}\textbf{23.33} & \cellcolor{linecolor2}\textbf{44.4} & 0 & 6.6 & \cellcolor{linecolor2}5.33 & \cellcolor{linecolor2}10.47 \\
Play Tic-Tac-Toe & 1.33 & 8.23 & 0 & 0 & \cellcolor{linecolor2}\textbf{58.67} & \cellcolor{linecolor2}64.07 & 9.33 & 45.57 & 0 & 10.7 & \cellcolor{linecolor2}53.33 & \cellcolor{linecolor2}\textbf{70.47} \\
Play Xylophone & \cellcolor{linecolor2}0 & \cellcolor{linecolor2}0 & \cellcolor{linecolor2}0 & \cellcolor{linecolor2}0 & \cellcolor{linecolor2}0 & \cellcolor{linecolor2}0 & \cellcolor{linecolor2}0 & \cellcolor{linecolor2}0 & \cellcolor{linecolor2}\textbf{8} & \cellcolor{linecolor2}\textbf{8} & \cellcolor{linecolor2}0 & \cellcolor{linecolor2}0 \\
Plug In Charger & 0 & 0 & 0 & 0 & 4 & 4 & \cellcolor{linecolor2}16.67 & \cellcolor{linecolor2}16.67 & 0 & 0 & \cellcolor{linecolor2}\textbf{17.33} & \cellcolor{linecolor2}\textbf{17.33} \\
Pour Balls into Vase & 13.33 & 13.33 & 0 & 0 & 17.33 & 17.33 & \cellcolor{linecolor2}60.67 & \cellcolor{linecolor2}60.67 & 4 & 4 & \cellcolor{linecolor2}\textbf{62.67} & \cellcolor{linecolor2}\textbf{62.67} \\
Pour Liquid into Cup & 28 & 28 & 0 & 0 & 54.67 & 54.67 & \cellcolor{linecolor2}\textbf{68} & \cellcolor{linecolor2}\textbf{68} & 8 & 8 & \cellcolor{linecolor2}65.33 & \cellcolor{linecolor2}65.33 \\
Pour Liquid into Cup (Rand.) & 1.33 & 1.33 & 0 & 0 & 14.67 & 14.67 & \cellcolor{linecolor2}32 & \cellcolor{linecolor2}32 & 0 & 0 & \cellcolor{linecolor2}\textbf{60} & \cellcolor{linecolor2}\textbf{60} \\
Pour by Language & \cellcolor{linecolor2}\textbf{0} & \cellcolor{linecolor2}0 & \cellcolor{linecolor2}\textbf{0} & \cellcolor{linecolor2}0 & \cellcolor{linecolor2}\textbf{0} & \cellcolor{linecolor2}0 & \cellcolor{linecolor2}\textbf{0} & \cellcolor{linecolor2}0 & \cellcolor{linecolor2}\textbf{0} & \cellcolor{linecolor2}\textbf{0.4} & \cellcolor{linecolor2}\textbf{0} & \cellcolor{linecolor2}0 \\
Press By Number & 0 & 0 & 0 & 0 & 0 & 0 & \cellcolor{linecolor2}\textbf{96} & \cellcolor{linecolor2}\textbf{96} & \cellcolor{linecolor2}70 & \cellcolor{linecolor2}70 & 30.67 & 30.67 \\
Push T & 0 & 0 & 0 & 0 & 0 & 0 & 2.67 & 2.67 & \cellcolor{linecolor2}\textbf{68} & \cellcolor{linecolor2}\textbf{68} & \cellcolor{linecolor2}9.33 & \cellcolor{linecolor2}9.33 \\
Put Bottles into Dustbin & 69.33 & 79.93 & 40 & 57.37 & \cellcolor{linecolor2}91.33 & \cellcolor{linecolor2}94.03 & \cellcolor{linecolor2}\textbf{94.67} & \cellcolor{linecolor2}\textbf{96.5} & 10 & 35.3 & 85.33 & 90.1 \\
Solve Equation & 0 & 0 & 0 & 0 & 0 & 0 & 0 & 0 & \cellcolor{linecolor2}\textbf{40} & \cellcolor{linecolor2}\textbf{40} & \cellcolor{linecolor2}33.33 & \cellcolor{linecolor2}33.33 \\
Sort Nesting Dolls by Size & 10.67 & 10.67 & 0 & 0 & 9.33 & 9.33 & \cellcolor{linecolor2}\textbf{34.67} & \cellcolor{linecolor2}\textbf{34.67} & \cellcolor{linecolor2}16 & \cellcolor{linecolor2}16 & 14.67 & 14.67 \\
Sort Nesting Dolls by Size (Rand.) & 0 & 0 & 0 & 0 & 0 & 0 & 2.67 & 2.67 & \cellcolor{linecolor2}\textbf{20} & \cellcolor{linecolor2}\textbf{20} & \cellcolor{linecolor2}5.33 & \cellcolor{linecolor2}5.33 \\
Stack Blocks & 13.33 & 22.53 & 0 & 5.4 & 14.67 & 25.27 & 86.67 & 88.47 & \cellcolor{linecolor2}88 & \cellcolor{linecolor2}89.8 & \cellcolor{linecolor2}\textbf{96} & \cellcolor{linecolor2}\textbf{96} \\
Stack Blocks (Rand.) & 0 & 1.2 & 0 & 0 & 0 & 2.2 & 2.67 & 14.87 & \cellcolor{linecolor2}\textbf{84} & \cellcolor{linecolor2}\textbf{86.4} & \cellcolor{linecolor2}21.33 & \cellcolor{linecolor2}30.2 \\
Stack Blocks by Language & 0 & 1.73 & 0 & 0 & 0 & 0.93 & 12.67 & 13.6 & \cellcolor{linecolor2}40 & \cellcolor{linecolor2}48 & \cellcolor{linecolor2}\textbf{48} & \cellcolor{linecolor2}\textbf{56} \\
Stack Bowls & 72 & 76 & 2.67 & 5.87 & 88 & 89.6 & \cellcolor{linecolor2}90.67 & \cellcolor{linecolor2}91.87 & 64 & 68.8 & \cellcolor{linecolor2}\textbf{94.67} & \cellcolor{linecolor2}\textbf{95.47} \\
Stack Bowls (Rand.) & 4 & 14.2 & 0 & 0.8 & 2.67 & 10.27 & 5.33 & 19.33 & \cellcolor{linecolor2}60 & \cellcolor{linecolor2}64.2 & \cellcolor{linecolor2}\textbf{66.67} & \cellcolor{linecolor2}\textbf{71.07} \\
Store Laptop and Headphones & 9.33 & 19.2 & 0 & 0.8 & \cellcolor{linecolor2}25.33 & \cellcolor{linecolor2}44.27 & \cellcolor{linecolor2}\textbf{45.33} & \cellcolor{linecolor2}\textbf{57.07} & 0 & 0.8 & 21.33 & 34.73 \\
Store Tools in Toolbox & \cellcolor{linecolor2}0 & 0.17 & \cellcolor{linecolor2}0 & 0 & \cellcolor{linecolor2}0 & 0.33 & \cellcolor{linecolor2}0 & 0 & \cellcolor{linecolor2}0 & \cellcolor{linecolor2}\textbf{2.5} & \cellcolor{linecolor2}\textbf{1.33} & \cellcolor{linecolor2}1.33 \\
Swap Blocks & 0 & 0 & 0 & 0 & 0.67 & 0.67 & \cellcolor{linecolor2}26 & \cellcolor{linecolor2}26 & 0 & 0 & \cellcolor{linecolor2}\textbf{48} & \cellcolor{linecolor2}\textbf{48} \\
Swap T & 0.67 & 0.67 & 0 & 0 & 0 & 0 & \cellcolor{linecolor2}25.33 & \cellcolor{linecolor2}25.33 & 18 & 18 & \cellcolor{linecolor2}\textbf{41.33} & \cellcolor{linecolor2}\textbf{41.33} \\
Sweep Blocks & 0 & 0 & 0 & 0 & 2.67 & 2.67 & \cellcolor{linecolor2}\textbf{20} & \cellcolor{linecolor2}\textbf{20} & 8 & 8 & \cellcolor{linecolor2}9.33 & \cellcolor{linecolor2}9.33 \\
Sweep Blocks (Rand.) & \cellcolor{linecolor2}0 & \cellcolor{linecolor2}0 & \cellcolor{linecolor2}0 & \cellcolor{linecolor2}0 & \cellcolor{linecolor2}0 & \cellcolor{linecolor2}0 & \cellcolor{linecolor2}\textbf{1.33} & \cellcolor{linecolor2}\textbf{1.33} & \cellcolor{linecolor2}0 & \cellcolor{linecolor2}0 & \cellcolor{linecolor2}0 & \cellcolor{linecolor2}0 \\
\midrule
Mean (50 variants) & 7.92 & 12.62 & 1.84 & 3.38 & 13.79 & 19.34 & \cellcolor{linecolor2}32.57 & \cellcolor{linecolor2}39.68 & 24.16 & 29.80 & \cellcolor{linecolor2}\textbf{34.16} & \cellcolor{linecolor2}\textbf{41.53} \\
\bottomrule
\end{tabular*}
\par\smallskip
\begin{minipage}{0.96\linewidth}\footnotesize Baseline results come from the \href{https://robodojo-benchmark.com/leaderboard?bench=sim}{official RoboDojo leaderboard}~\cite{chen2026robodojo}. Rand.\ denotes a randomized variant. The mean weights the 50 displayed variants equally. Table~\ref{table:robodojo_comparison} reports the benchmark aggregate. Green marks the two highest distinct values per task and metric, with the best in bold.\end{minipage}
\end{table}
\clearpage
\end{document}